\documentclass[10pt,twocolumn,letterpaper]{article}
\usepackage[pagenumbers]{cvpr}
\usepackage[T1]{fontenc}

\definecolor{cvprblue}{rgb}{0.21,0.49,0.74}
\usepackage[pagebackref,breaklinks,colorlinks,allcolors=cvprblue]{hyperref}
\def\confName{CVPR}
\def\confYear{2027}

\title{GeoAct: Explicit Geometric Action Decoding for Vision-Language-Action Models}
\author{Jiahui Zhang\quad Dingran Dong\quad Yanfang Li\quad Jianhui Zhang \\[3pt] Liqi Yan\quad Bin Lin\quad Chao Yang\quad Pan Li}
\hypersetup{pdftitle={GeoAct: Explicit Geometric Action Decoding for Vision-Language-Action Models},pdfauthor={Jiahui Zhang, Dingran Dong, Yanfang Li, Jianhui Zhang, Liqi Yan, Bin Lin, Chao Yang, Pan Li}}
\date{}
\usepackage{amsmath,amssymb,booktabs,array,tabularx}
\usepackage{colortbl,multirow,float}
\definecolor{geoactrow}{gray}{0.94}

\begin{document}

\maketitle

\begin{abstract}
Vision-language-action (VLA) models provide an important foundation for generalist robot manipulation. Existing methods typically predict control commands conditioned on visual and language features. Although visual features retain information about changes in target position, the action expert must implicitly learn to translate this information into robot motion. Generated actions can therefore depend on demonstration layouts and struggle to adjust to target position changes during execution. We propose GeoAct, an Explicit Geometric Action Decoding framework that changes the action expert's output representation and decoding to generate motion relative to the interaction target. It consists of two connected modules. Task-related target selection (TTS) selects interaction targets from instructions and observations, providing a reference position for action generation. Geometric action decoding (GAD) defines image-plane motion directions relative to the target, uses the action expert's predictions to determine movement magnitudes, and converts the resulting image displacement and depth change into three-dimensional control commands using camera intrinsics and extrinsics. Thus, the action expert learns motion relative to the target, allowing actions to adjust as its position changes. Extensive experiments across multiple simulation benchmarks and real-world robot tasks demonstrate the superiority of our proposed method, particularly in adapting to changes in object layouts and perturbations to the robot's initial state, while maintaining a lightweight model.
\end{abstract}

\section{Introduction}

\begin{figure}[tbp]
\centering
\includegraphics[width=0.978632\columnwidth,trim=2.0bp 5.9bp 3.0bp 5.5bp,clip]{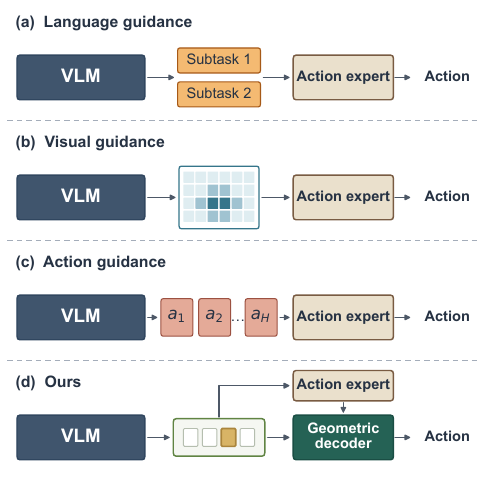}
\caption{Different forms of action guidance. (a) Language guidance uses subtask descriptions to guide action generation. (b) Visual guidance provides intermediate visual information. (c) Action guidance provides reference action sequences. (d) Our method uses selected target features to guide the action expert and target positions to generate robot actions through GAD.}
\label{fig:1}
\end{figure}
To improve the generalization of robot policies across tasks and environments \cite{ref28,ref29,ref30,ref36,ref40,ref65}, recent work has widely adopted vision-language-action (VLA) models. These models use pretrained vision-language models (VLMs) to encode images and instructions, then generate actions conditioned on the resulting features \cite{ref1,ref2,ref3,ref4,ref5,ref35,ref51,ref75}. Some studies use language reasoning to provide task guidance \cite{ref20,ref33,ref74,ref75}, as shown in Fig.~\ref{fig:1}(a). Others use visual predictions to describe expected states and motions \cite{ref6,ref15,ref16,ref21,ref66}, as shown in Fig.~\ref{fig:1}(b). In addition to language and visual guidance, some studies introduce reference trajectories and action priors directly in the action space to guide the action expert \cite{ref7}, as shown in Fig.~\ref{fig:1}(c).

Although these methods improve action generation through intermediate guidance, the action expert must still implicitly learn to translate visual target position information into robot motion. When this translation relies on positional relationships learned from demonstrations, the generated actions struggle to fully adjust to changes in target position. We argue that the visual target should condition action generation and that its position should directly participate in action generation, allowing predicted motion to adjust to the current target position.

To this end, we propose an explicit geometric action decoding framework and build GeoAct on the lightweight SmolVLA \cite{ref4}, as shown in Fig.~\ref{fig:1}(d). This framework changes the action expert's output representation and decoding. Within this framework, task-related target selection (TTS) selects an interaction target for each action step from instructions and observations, passing its local features to the action expert and its position to geometric action decoding (GAD). GAD uses the target's position relative to the end effector to define image-plane motion directions. The action expert predicts movement magnitudes along these directions and a depth change. GAD converts the resulting image displacement and depth change into three-dimensional control commands using camera intrinsics and extrinsics.

We evaluate GeoAct on simulation benchmarks and a physical UR5 robot across manipulation tasks and environmental changes. GeoAct improves manipulation success rates and robustness to perturbations while reliably executing long-horizon tasks on the physical robot. We also vary target positions and compare action representations to examine how visual targets affect action decoding. Representing actions relative to the target helps the robot adjust its motion when the target moves, improving manipulation performance.

We make three main contributions.
\begin{enumerate}
\item We propose an Explicit Geometric Action Decoding framework. Our method uses the relative position between the interaction target and the end effector to represent actions, then uses camera geometry to convert the predicted relative motion into control commands. This lets the target position directly guide action generation.
\item We develop GeoAct, a lightweight VLA model that combines TTS with GAD. GeoAct connects target identification and motion generation within a single policy, improving the manipulation capabilities of lightweight models.
\item We evaluate GeoAct across multiple simulation benchmarks and real-world robot tasks. GeoAct improves manipulation success rates and adapts better to changes in object layouts and perturbations to the robot's initial state.
\end{enumerate}

\section{Related Work}
\subsection{Vision-Language-Action Models}
VLA models adapt pretrained VLMs with robot demonstrations to generate robot actions from images and task instructions \cite{ref1,ref2,ref3,ref4}. RT-2 and OpenVLA discretize continuous actions into tokens and generate control commands through autoregressive prediction \cite{ref1,ref2}. $\pi_0$ introduces a flow-matching action expert that generates continuous action sequences conditioned on vision-language features \cite{ref3}. Dita uses a diffusion Transformer to generate continuous actions \cite{ref23}. As models are increasingly deployed on physical robots, lightweight architectures and execution efficiency have received more attention \cite{ref4,ref13,ref69,ref70}. SmolVLA uses a compact VLM and action expert to reduce the resources required for policy training and deployment \cite{ref4}. Evo-1 further connects vision-language representations with action generation through staged training, preserving pretrained perception capabilities in a lightweight model \cite{ref69}. For moving objects, DynamicVLA combines a compact model with continuous inference, overlapping action generation with robot execution and adjusting the remaining action sequence according to latency \cite{ref70}. These studies advance lightweight robot policies through model scale, training methods, and execution mechanisms.

\begin{figure*}[tbp]
\centering
\includegraphics[width=0.965278\textwidth,trim=14.0bp 4.0bp 8.5bp 16.5bp,clip]{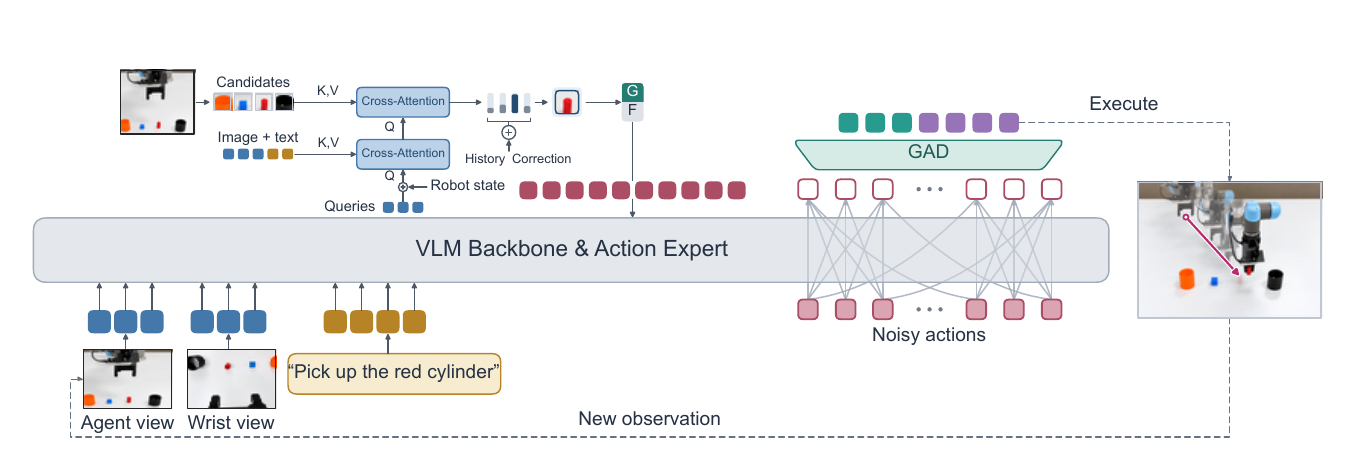}
\caption{Overview of GeoAct. TTS adds robot state to each action-step query. The query attends to image and instruction features, then to candidate features. HC refines candidate scores from past observations. The selected target's features guide the action expert. GAD uses the target position to decode translation in geometric mode (G). Free mode (F) retains the original translation representation. New observations start the next control cycle.}
\label{fig:architecture}
\end{figure*}

\subsection{Intermediate Guidance}
Early work uses large models to plan task steps and selects operations according to the robot's execution capabilities \cite{ref31,ref32}. Subsequent research introduces intermediate representations such as manipulation descriptions, subgoal images, and reference trajectories to provide task and motion information for action generation \cite{ref6,ref7,ref15,ref20,ref21,ref33,ref66}. RT-H predicts fine-grained motion descriptions and conditions low-level action generation on them \cite{ref33}. ECoT organizes task planning, object positions, and motion reasoning into intermediate steps, grounding action prediction in the current scene \cite{ref20}. Visual guidance expresses manipulation intent through images and trajectories: CoT-VLA generates subgoal images and uses them to predict short action sequences \cite{ref6}. HAMSTER predicts end-effector paths in the image plane for a low-level policy to execute \cite{ref15}. MolmoAct uses depth information to generate editable motion trajectories before predicting robot actions, connecting spatial perception, motion planning, and execution \cite{ref16}. TraceVLA uses historical visual traces to guide action prediction \cite{ref22}. In action space, ACoT-VLA jointly guides final action generation with reference trajectories and latent action priors \cite{ref7}. These studies explore the content of intermediate guidance and its integration into policies. GeoAct further uses selected target positions in action decoding to provide explicit coordinates for predicted motion.

\subsection{Geometry for Robotic Manipulation}
Geometric information can directly constrain or determine robot motion. Classical visual servoing computes camera or robot motion from the error between current and desired image features \cite{ref10,ref56}. For object manipulation, kPAM uses semantic keypoints to specify manipulation constraints \cite{ref49}, and KPAM 2.0 extends this approach to object-relative velocity and force control \cite{ref50}. KITE selects keypoints based on language instructions and uses them to predict motion waypoints \cite{ref42}. ReKep generates robot actions by constraining relationships between keypoints \cite{ref27}. VoxPoser constructs three-dimensional value maps from language instructions and uses them to plan motion \cite{ref34}. HAN adds an offset to a target keypoint in three-dimensional space, then uses a scalar gain to scale the displacement toward the resulting point \cite{ref78}.

Geometry also informs how learned policies represent observations and actions. Existing policies predict actions from spatial image features \cite{ref24} or three-dimensional scene representations \cite{ref37,ref38,ref25}. Some use three-dimensional scene representations to condition diffusion models for action generation \cite{ref26,ref39}. Among VLA models, PointVLA and GeomVLA incorporate three-dimensional scene information into their policies \cite{ref76,ref72}. SpatialVLA adds three-dimensional position encodings to visual features and represents robot motion using adaptive action grids \cite{ref9}. BridgeVLA projects three-dimensional observations into multiple views and predicts action heatmaps in the corresponding image spaces \cite{ref71}. For action representation, MCF-Proto predicts a local coordinate frame from policy features, composes actions in that frame, and transforms them back into the world frame \cite{ref73}. GeoAct uses the selected interaction target's position as a reference position. GAD uses this reference to define image-plane motion directions relative to the target and converts the action expert's predictions into three-dimensional control commands, allowing the generated actions to adjust to changes in target position.

\section{Method}
This section introduces the explicit geometric action decoding framework. We first formulate the method (Sec.~\ref{sec:formulation}), then describe TTS (Sec.~\ref{sec:tts}) and GAD (Sec.~\ref{sec:gad}), followed by action generation and training of the action expert (Sec.~\ref{sec:training}).

\subsection{Target-Guided Action Generation}\label{sec:formulation}
At time $t$, the multimodal context $x_t=(o_t,\mathbf{s}_t,\ell)$ consists of visual observations $o_t$, the robot state $\mathbf{s}_t$, and the task instruction $\ell$. The policy generates an action chunk $A_t=(\mathbf{a}_{t,h})_{h=1}^{H}$ of length $H$, where each action contains a three-dimensional end-effector translation, a three-dimensional rotation increment, and a gripper command.

\noindent\textbf{Standard VLA:} A conventional VLA generates actions directly from the current context $x_t$:
\begin{equation}A_t\sim\pi_\theta(\cdot\mid x_t).\label{eq:1}\end{equation}

\noindent\textbf{GeoAct:} Our core idea is to use the relative position between the current interaction target and the robot end effector directly in action decoding. To this end, the action expert predicts motion encodings relative to the selected target, and GAD converts them into robot actions. As shown in Fig.~\ref{fig:architecture}, the method consists of two sequential stages:
\begin{equation}Q_t=S_\theta(x_t),\label{eq:2}\end{equation}
\begin{equation}Z_t\sim p_\theta(\cdot\mid x_t,Q_t),\quad A_t=D(Z_t,Q_t;C_t^{\mathrm{geo}}).\label{eq:3}\end{equation}
First, the model uses $x_t$ to select an interaction target for each action step. The resulting $Q_t$ contains the target positions and local visual features. The action expert then generates motion encodings $Z_t$ conditioned on target features, and GAD produces actions $A_t$. Here, $C_t^{\mathrm{geo}}$ denotes the current geometric state required for decoding, allowing the relative position between the target and the end effector to directly participate in robot displacement generation.

\subsection{Task-Related Target Selection}\label{sec:tts}
To implement TTS in Eq.~\eqref{eq:2}, we use a multiscale CNN to generate target heatmaps from two camera views and the task instruction. We extract local peaks from the primary-view heatmap and read the corresponding visual features to construct the candidate set $U=\{(\mathbf{q}_i,\mathbf{f}_i)\}_{i=1}^{K}$. Here, $\mathbf{q}_i$ is the normalized image position of a local peak, and $\mathbf{f}_i$ is the target feature. The localization network is pretrained with point-based heatmap supervision \cite{ref44} and feature modulation \cite{ref45}.

\noindent\textbf{Task-Related Queries.} Given the candidates, we combine the task instruction with the current observation to determine an interaction target for each prediction step. Since interaction objects within an action chunk change with the manipulation stage, we assign a learnable query $\mathbf{z}_h$ to each prediction step $h$ and add a projection of robot state $\mathbf{s}_t$. The query first reads the sequence $\mathbf{X}$ of image features and language instruction embeddings through cross-attention, then reads primary-view candidate features $\mathbf{F}$:
\begin{equation}\begin{aligned}
\mathbf{z}_h^{(0)}&=\mathbf{z}_h+\mathbf{W}_s \mathbf{s}_t,\\
\mathbf{z}_h^{(1)}&=\mathbf{z}_h^{(0)}+\operatorname{CA}(\mathbf{z}_h^{(0)},\mathbf{X},\mathbf{X}),\\
\mathbf{h}_h&=\mathbf{z}_h^{(1)}+\operatorname{CA}(\mathbf{z}_h^{(1)},\mathbf{F},\mathbf{F}).
\end{aligned}\label{eq:4}\end{equation}
Here, $\mathbf{W}_s$ projects robot state into the query feature space, and $\operatorname{CA}(Q,K,V)$ denotes cross-attention \cite{ref46}. The first read combines the query with task and scene information. The second associates the updated query with specific candidates. Both reads use residual connections to obtain the interaction representation $\mathbf{h}_h$ for subsequent candidate scoring and target selection.

\noindent\textbf{Target Selection.} Using the interaction representation $\mathbf{h}_h$, we score how well each candidate matches the current action step. Specifically, $\mathbf{h}_h$ and target feature $\mathbf{f}_i$ are separately linearly projected, and their dot product gives the matching score. We then introduce history correction (HC), which uses target motion information from past visual observations to adjust these matching scores. The corrected score is:
\begin{equation}b_{h,i}=\frac{(\mathbf{W}_q \mathbf{h}_h)^\top(\mathbf{W}_k \mathbf{f}_i)}{\sqrt{d_{\mathrm{attn}}}}+\delta_{h,i}.\label{eq:5}\end{equation}
For action step $h$, we select the highest-scoring candidate from $U$ as the interaction target. The image position $\mathbf{q}_i$ and target feature $\mathbf{f}_i$ of this candidate are denoted by $\mathbf{q}_h$ and $\mathbf{f}_h$ for this step. The position $\mathbf{q}_h$ is used for GAD, and the target feature $\mathbf{f}_h$ conditions the action expert. When the candidate set is empty, the target is marked as invalid and free-mode decoding is activated.

\begin{table*}[tbp]
\centering
\caption{Comparison on the LIBERO benchmark. Our models are trained on the LIBERO dataset. Results are average success rates (\%). Results are reported using the best-performing prediction and execution horizons for each model. The best results are highlighted in bold. Our method and the SmolVLA baseline are highlighted in gray. $\diamond$ denotes a frozen VLM backbone.}
\label{tab:1}
\small

\begin{tabularx}{\textwidth}{@{}>{\columncolor{white}[0pt][\tabcolsep]}lr>{\raggedleft\arraybackslash}X>{\raggedleft\arraybackslash}X>{\raggedleft\arraybackslash}X>{\raggedleft\arraybackslash}X>{\columncolor{white}[\tabcolsep][0pt]\raggedleft\arraybackslash}X@{}}
\toprule
Method & \mbox{Parameters (B)} & Spatial & Object & Goal & Long & Average \\
\midrule
ACT \cite{ref48} & 0.08 & 77.9 & 58.6 & 70.3 & 48.0 & 63.7 \\
Diffusion Policy \cite{ref18} & --- & 78.3 & 92.5 & 68.3 & 50.5 & 72.4 \\
Octo \cite{ref30} & 0.093 & 78.9 & 85.7 & 84.6 & 51.1 & 75.1 \\
\midrule
OpenVLA \cite{ref2} & 7.0 & 84.7 & 88.4 & 79.2 & 53.7 & 76.5 \\
SpatialVLA \cite{ref9} & 4.0 & 88.2 & 89.9 & 78.6 & 55.5 & 78.1 \\
GR00T-N1 \cite{ref51} & 2.2 & 94.4 & 97.6 & 93.0 & 90.6 & 93.9 \\
$\pi_0$ \cite{ref3} & 3.3 & 96.8 & 98.8 & 95.8 & 85.2 & 94.2 \\
UniVLA \cite{bu2025learning} & 7.0 & 96.5 & 96.8 & 95.6 & 92.0 & 95.2 \\
InternVLA-M1 \cite{internvlam1} & 4.1 & 98.0 & \textbf{99.0} & 93.8 & 92.6 & 95.9 \\
$\pi_{0.5}$ \cite{ref5,ref17} & 3.35 & \textbf{98.8} & 98.2 & \textbf{98.0} & 92.4 & 96.9 \\
OpenVLA-OFT \cite{ref13} & 7.0 & 97.6 & 98.4 & 97.9 & \textbf{94.5} & \textbf{97.1} \\
\midrule
\rowcolor{geoactrow}
SmolVLA \cite{ref4} & 0.45 & 79.4 & 96.6 & 91.8 & 71.2 & 84.8 \\
\rowcolor{geoactrow}
\textbf{Ours}$^{\diamond}$ & 0.45 & 97.2 & 98.8 & 95.4 & 92.4 & 96.0 \\
\bottomrule
\end{tabularx}
\end{table*}

\subsection{Geometric Action Decoding}\label{sec:gad}
GAD uses the interaction target's relative position to the end effector to determine the motion direction and convert the action expert's motion parameters into robot displacements.

\noindent\textbf{Target-Relative Motion.} Let $\mathbf{q}_h$ denote the selected target's image position for action step $h$ and $\mathbf{c}$ the current end effector. Before grasping, the end effector is represented by its image projection. Once object carrying is detected, it switches to the image center of the carried object. The relative vector $\mathbf{e}=\mathbf{q}_h-\mathbf{c}$ points from the end effector toward the target.

Using this reference, the action expert generates a motion coefficient $\alpha$ along the target direction, a motion coefficient $\beta$ along the perpendicular direction, and a depth increment $\Delta d$. The image-plane displacement combines motion in the two directions:
\begin{equation}\Delta \mathbf{u}=\alpha \mathbf{e}+\beta \mathbf{R} \mathbf{e},\qquad\alpha\geq0.\label{eq:6}\end{equation}
Here, $\mathbf{R}$ rotates the target direction by $90^\circ$ to obtain the direction perpendicular to $\mathbf{e}$ in the image plane. The nonnegative constraint on $\alpha$ prevents the target-direction motion component from reversing. The robot also needs to correct offsets along the perpendicular direction and adjust its approach position, so $\beta$ can be positive or negative, allowing adjustments in either direction while moving toward the target. When the target direction changes, $\mathbf{e}$ and $\mathbf{R} \mathbf{e}$ rotate together. The same $\alpha$ and $\beta$ then produce motion along the updated target and perpendicular directions, allowing the decoded displacement to follow the target's position.

\noindent\textbf{Camera Geometry.} Given the image-plane displacement, we combine it with the depth increment to recover the end-effector position after motion. First, the current end-effector position and camera calibration give its image coordinates $\mathbf{u}$ and depth $d$ along the camera's optical axis. We then add the predicted increments:
\begin{equation}\mathbf{u}^{+}=\mathbf{u}+\Delta \mathbf{u},\qquad d^{+}=\max(d_{\min},d+\Delta d).\label{eq:7}\end{equation}
Here, $d_{\min}$ is the lower bound on depth. The updated image position defines a viewing ray, and the depth locates the end effector on that ray. Camera intrinsics recover the three-dimensional position in the camera frame, and extrinsics transform it into the robot frame \cite{ref47}. Denoting this process by $\Pi^{-1}$, we obtain the desired end-effector position and generate a translation command from its difference to the current position:
\begin{equation}\begin{aligned}\mathbf{p}^{+}&=\Pi^{-1}(\mathbf{u}^{+},d^{+}),\\\mathbf{a}^{\mathrm{xyz}}&=\operatorname{clip}((\mathbf{p}^{+}-\mathbf{p})/\kappa,-1,1).\end{aligned}\label{eq:8}\end{equation}
Here, $\mathbf{p}$ is the current end-effector position, $\kappa$ converts displacement into the controller's command scale, and clip limits each component to the allowed range. Rotation and gripper commands retain their original representations.

\subsection{Action Expert And Training}\label{sec:training}
GAD converts motion encodings into robot actions. The action expert generates these encodings from current observations and the selected target. We describe how to construct its conditioning inputs and train the model.

\noindent\textbf{Mode Prediction.} Wrist-view information supplements the interaction representation $\mathbf{h}_h$ with translation information, yielding $\widetilde{\mathbf{h}}_h$. A mode prediction head combines this representation with the selected target feature $\mathbf{f}_h$ to select geometric or free mode. Geometric mode uses the target position to decode translation, while free mode retains the original translation representation. The two features are then combined with the mode embedding to form the action condition:
\begin{equation}\mathbf{g}_h=P(\widetilde{\mathbf{h}}_h+\mathbf{f}_h+E(m_h)),\label{eq:9}\end{equation}
Here, $E$ embeds the mode, and $P$ projects the fused features into conditioning tokens. The shared action expert uses these tokens, noisy action encodings, and vision-language context as inputs to generate action encodings.

\noindent\textbf{Training Objective.} We train the action expert with the standard flow-matching loss $\mathcal L_{\mathrm{FM}}$ \cite{ref19} and add a geometric loss $\mathcal L_{\mathrm{geo}}$ to constrain how translation encoding errors affect decoded robot displacements. In geometric mode, this loss uses the decoder's Jacobian to map translation encoding errors into control-command space. We also use a supervised loss $\mathcal L_{\mathrm{sel}}$ to train target selection and mode prediction. The overall training objective is:
\begin{equation}\mathcal L=\mathcal L_{\mathrm{FM}}+\lambda_{\mathrm{geo}}\mathcal L_{\mathrm{geo}}+\lambda_{\mathrm{sel}}\mathcal L_{\mathrm{sel}}.\label{eq:12}\end{equation}
Here, $\lambda_{\mathrm{geo}}$ and $\lambda_{\mathrm{sel}}$ control the weights of the geometric loss and the supervised loss for target selection and mode prediction, respectively.

\noindent\textbf{Training And Inference.} We freeze the VLM backbone and localization network by default. Target selection and mode prediction can be unstable early in training. To stabilize optimization, we construct action conditions from ground-truth target and mode annotations, reducing the impact of selection errors on action expert training. At inference, the model uses its own target and mode predictions to generate actions and updates them from new observations after execution.

\begin{table*}[tbp]
\centering
\caption{Success rates (\%) on LIBERO-Plus. The best results are highlighted in bold. Our method and the SmolVLA baseline are highlighted in gray. $\diamond$ denotes a frozen VLM backbone.}
\label{tab:2}

\small
\setlength{\tabcolsep}{6.97327pt}
\begin{tabular}{lrrrrrrrrr}
\toprule
Method & Parameters (B) & Camera & Robot & Language & Light & Background & Noise & Layout & Overall \\
\midrule
ACT \cite{ref48} & 0.08 & 85.4 & 29.3 & 85.5 & 84.2 & 78.2 & 85.3 & 62.0 & 72.3 \\
Diffusion Policy \cite{ref18} & --- & 83.4 & 25.3 & \textbf{86.7} & 84.5 & 81.0 & 85.8 & 63.9 & 72.2 \\
Octo \cite{ref30} & 0.093 & 75.9 & 42.8 & 48.6 & 79.3 & 67.8 & 80.1 & 58.5 & 64.1 \\
$\pi_0$$^{\diamond}$ \cite{ref3} & 3.3 & 79.6 & 21.1 & 72.5 & 84.7 & 86.2 & 68.3 & 69.4 & 67.4 \\
$\pi_{0.5}$$^{\diamond}$ \cite{ref5} & 3.35 & 70.3 & 41.7 & 81.1 & \textbf{97.3} & 94.6 & 71.8 & \textbf{84.9} & 75.7 \\
\midrule
\rowcolor{geoactrow}
SmolVLA$^{\diamond}$ \cite{ref4} & 0.45 & 89.6 & 21.6 & 39.9 & 90.1 & 84.0 & 88.9 & 68.1 & 67.6 \\
\rowcolor{geoactrow}
\textbf{Ours}$^{\diamond}$ & 0.45 & \textbf{90.6} & \textbf{54.2} & 58.7 & 96.4 & \textbf{94.9} & \textbf{93.9} & 80.4 & \textbf{80.2} \\
\bottomrule
\end{tabular}
\end{table*}

\section{Experiments}
We use simulation and real-world robot experiments to evaluate how target-relative action representations affect manipulation success rates and adaptation to changes in object layouts and the robot's initial state. Module ablations and target displacement experiments further examine the roles of individual modules, as well as how robot motion responds to changes in target position.

\subsection{Experimental Setup}

\noindent\textbf{Data Sources.} For simulation, we follow the official training splits of the corresponding benchmarks, LIBERO \cite{ref11}, LIBERO-Plus \cite{ref12}, and Meta-World \cite{ref52}, without introducing additional data. All simulation results are reported as task success rates. For real-world experiments, all training demonstrations are collected on our own robot platform.

\noindent\textbf{Training Configuration.} For simulation, our SmolVLA-based models are initialized from the official pretrained SmolVLA weights and trained for 100K steps on demonstrations from the corresponding tasks. For LIBERO, the batch size is 128, and the learning rate warms up to $5\times10^{-5}$ over the first 3,000 steps. The other simulation benchmarks use a batch size of 64, with the learning rate warming up to $10^{-4}$ over the first 1,000 steps and then following a cosine schedule to $2.5\times10^{-6}$ at the end of training. For real-world experiments, all models are initialized from their respective official base checkpoints and trained for 60K steps with a peak learning rate of $5\times10^{-5}$. Training uses NVIDIA RTX PRO 6000 GPUs in bfloat16 precision. Inference evaluation uses a single NVIDIA RTX 4090 GPU.

\begin{figure}[tbp]
\centering
\includegraphics[width=1.0\linewidth,trim=1.5bp 1.5bp 1.5bp 0.5bp,clip]{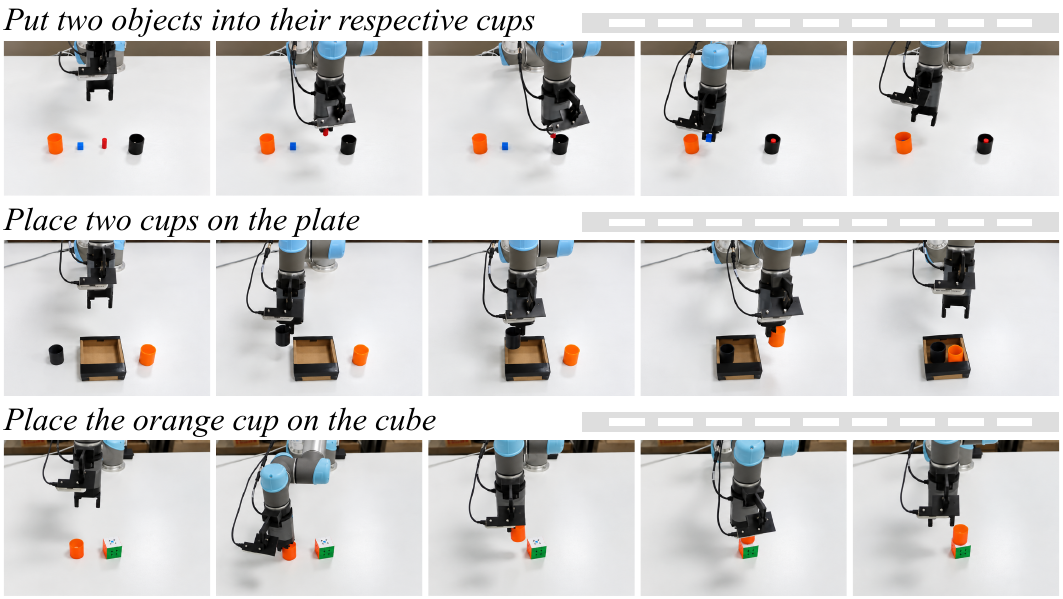}
\caption{GeoAct performing three real-world manipulation tasks on the UR5 robot.}
\label{fig:3}
\end{figure}

\subsection{Evaluation Results}

\noindent\textbf{LIBERO Benchmark.} LIBERO comprises four task suites, Spatial, Object, Goal, and Long, evaluating spatial relationships, object variations, task goals, and long-horizon manipulation, respectively. Each suite contains 10 tasks, with 50 demonstrations per task. Each task is evaluated over 50 episodes, for a total of 2,000 episodes.
As shown in Table~\ref{tab:1}, GeoAct achieves an average success rate of 96.0\% with approximately 0.45B parameters, outperforming most larger models and remaining competitive with leading models. Improvements are particularly pronounced on Spatial and Long. These tasks require the robot to grasp and place objects at different positions or complete multiple interaction steps in sequence. Our method switches to the appropriate interaction target as manipulation progresses and captures position changes accurately, allowing subsequent operations to complete the task precisely.

\begin{figure}[t]
\centering
\includegraphics[width=0.970085\linewidth,trim=6.5bp 7.3bp 0.5bp 4.5bp,clip]{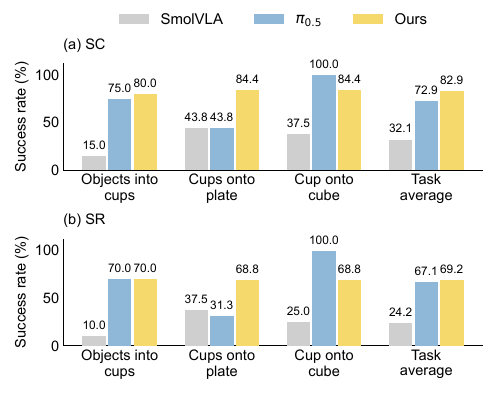}
\caption{Real-world results (\%). SC denotes the subtask completion score, and SR denotes the full-task success rate. All models shown use a frozen VLM backbone.}
\label{fig:real_results}
\end{figure}

\noindent\textbf{LIBERO-Plus Benchmark.} Built on LIBERO, this benchmark evaluates adaptation to changes in object layouts, robot initial states, camera viewpoints, and scene appearance over 10,030 episodes.

We optimize the model directly on the LIBERO-Plus dataset. As shown in Table~\ref{tab:2}, our method outperforms SmolVLA across all perturbation categories and achieves the highest overall average success rate among all methods. The largest improvement over SmolVLA occurs under robot initial-state perturbations (Robot), reaching +32.6 percentage points, with a clear gain under object layout perturbations (Layout) as well. Changes in the robot's starting position or the object's location alter the direction needed for the end effector to approach the target. Our method uses the relative position between the current interaction target and the end effector in action generation, allowing the approach direction to adjust accordingly. These results show that GAD improves generalization and robust policy learning.

\noindent\textbf{Meta-World MT50.} Meta-World includes pushing, insertion, and articulated-object manipulation, with tasks grouped into Easy, Medium, Hard, and Very Hard. We use the MT50 multitask setting and evaluate 50 tasks over 500 episodes, scoring success by whether the task is fully completed. The simulation environment provides observations from a single camera.
With this single view, our method achieves the highest overall success rate in Table~\ref{tab:metaworld}, with more pronounced advantages on Hard and Very Hard tasks, which include object assembly, retrieval from holes, shelf placement, and tool use. These tasks require changes in interaction targets during approach, grasping, and movement, as well as action adjustments according to target positions. TTS and GAD directly support these two processes, respectively.

\begin{table}[tbp]
\centering
\caption{Success rates (\%) on Meta-World MT50. The best results are highlighted in bold. Our method and the SmolVLA baseline are highlighted in gray. $\diamond$ denotes a frozen VLM backbone.}
\label{tab:metaworld}
\small
\setlength{\tabcolsep}{2pt}

\begin{tabular}{@{}>{\columncolor{white}[0pt][\tabcolsep]}lrrrr>{\columncolor{white}[\tabcolsep][0pt]}r@{}}
\toprule
Method & Easy & Medium & Hard & Very Hard & Overall \\
\midrule
ACT \cite{ref48} & 86.1 & \textbf{83.6} & 76.7 & 46.0 & 80.4 \\
Diffusion Policy \cite{ref18} & 85.0 & 80.9 & 80.0 & 58.0 & 80.8 \\
Octo \cite{ref30} & 74.6 & 52.7 & 66.7 & 36.0 & 65.0 \\
$\pi_{0.5}$ \cite{ref5} & 85.4 & 78.2 & 80.0 & 62.0 & 80.8 \\
\midrule
\rowcolor{geoactrow}
SmolVLA$^{\diamond}$ \cite{ref4} & 83.6 & 67.3 & 61.7 & 72.0 & 76.2 \\
\rowcolor{geoactrow}
\textbf{Ours}$^{\diamond}$ & \textbf{90.4} & 81.8 & \textbf{86.7} & \textbf{88.0} & \textbf{87.8} \\
\bottomrule
\end{tabular}
\end{table}

\noindent\textbf{Real-World Deployment.} To further evaluate the applicability of the framework, we conduct extensive real-world experiments on a UR5 robot. As shown in Fig.~\ref{fig:3}, the three tasks are placing a red cylinder and a blue block into a black cup and an orange cup in sequence, placing the black and orange cups onto the same plate in sequence, and placing the orange cup onto a cube with different top-face colors. They examine sequential pick-and-place with different destinations, consecutive placement at a shared destination, and stacking under appearance changes, respectively. Each task uses different initial layouts.
As shown in Fig.~\ref{fig:real_results}, our method achieves the highest average SC and SR, with the largest advantage on the cups-onto-plate task. $\pi_{0.5}$ succeeds in all trials of the cup-onto-cube task and matches our SR on the objects-into-cups task. Its failures occur mainly when object positions are swapped, causing the robot to reverse the order specified by the instruction. Under the same type of layout changes, SmolVLA instead often fails to adjust its grasp and placement positions to the new target locations. These failures are associated with the policy's reliance on pick-and-place trajectories that are too closely tied to the object layouts in the demonstrations. In contrast, our method selects interaction targets based on the instruction and current observation and updates them as execution progresses, helping maintain the correct pick-and-place order across layouts. Further details on the real-world experiments are provided in the supplementary material.

\subsection{Ablation Studies}
To analyze the contribution of each design, we conduct systematic ablation experiments on LIBERO, using SmolVLA as the baseline. Additional ablations are provided in the supplementary material.

\begin{table}[tbp]
\centering
\caption{Ablation studies on LIBERO. All configurations predict and execute 10 actions per chunk. $\checkmark$ indicates that the corresponding module is used. Values are success rates (\%). The best results are highlighted in bold.}
\label{tab:4}
\small
\setlength{\tabcolsep}{2pt}

\begin{tabular*}{\columnwidth}{@{\extracolsep{\fill}}l|ccc|rrrrr@{}}
\toprule
Name & TTS & HC & GAD & Spatial & Object & Goal & Long & Avg. \\
\midrule
Baseline &  &  &  & 79.8 & 97.8 & 86.2 & 67.4 & 82.8 \\
\midrule
\#1 & $\checkmark$ &  &  & 83.4 & 97.6 & 89.6 & 73.0 & 85.9 \\
\#2 & $\checkmark$ & $\checkmark$ &  & 88.0 & \textbf{99.2} & 93.8 & 78.4 & 89.9 \\
\#3 & $\checkmark$ &  & $\checkmark$ & 96.6 & 99.0 & 95.2 & 87.2 & 94.5 \\
\#4 & $\checkmark$ & $\checkmark$ & $\checkmark$ & \textbf{97.2} & 98.8 & \textbf{95.4} & \textbf{92.4} & \textbf{96.0} \\
\bottomrule
\end{tabular*}
\end{table}

\begin{table}[tbp]
\centering
\caption{Ablation study on action chunk length. Values are success rates (\%). The best results are highlighted in bold.}
\label{tab:5}
\small
\setlength{\tabcolsep}{2pt}

\begin{tabular*}{\columnwidth}{@{\extracolsep{\fill}}lrrrrr@{}}
\toprule
$H=k$ & 5 & 10 & 15 & 30 & 50 \\
\midrule
SmolVLA & 76.9 & 82.8 & 81.8 & 76.0 & 60.7 \\
\textbf{Ours} & \textbf{90.1} & \textbf{96.0} & \textbf{93.1} & \textbf{90.3} & \textbf{82.5} \\
\bottomrule
\end{tabular*}
\end{table}

\begin{figure}[tbp]
\centering
\includegraphics[width=0.976496\columnwidth,trim=0bp 0bp 0bp 0bp,clip]{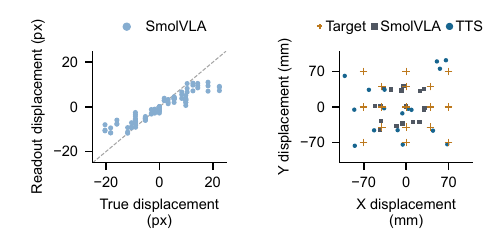}

\caption{Visual localization under target displacement. Left: true and readout displacements from SmolVLA visual features. Right: target positions, SmolVLA readouts, and candidate positions extracted by TTS in planar displacement coordinates.}
\label{fig:5}
\end{figure}

\begin{figure*}[tbp]

\centering
\includegraphics[width=0.984056\textwidth,trim=0bp 0bp 0bp 0bp,clip]{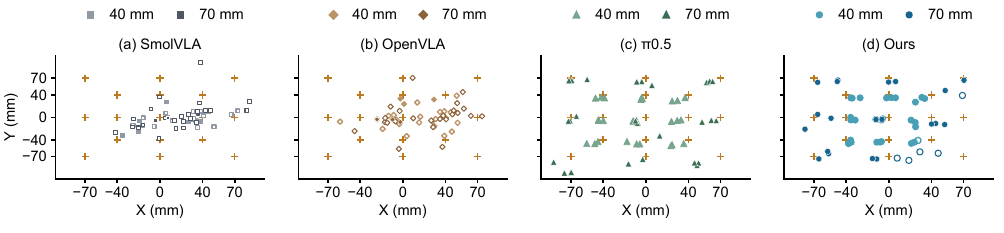}

\caption{End-effector positions generated by each model in response to target displacement. Crosses mark targets. Light/dark colors denote 40/70\,mm shifts. Filled markers show finger-contact centers at confirmed grasps. Hollow markers show end-effector positions without stable grasps.}
\label{fig:6}
\end{figure*}

\noindent\textbf{TTS.} As shown in Table~\ref{tab:4}, adding TTS to Baseline in ``\#1'' increases the average success rate by 3.1 percentage points. The same view often contains both the object to be grasped and the placement container, and the robot interacts with different targets as the task progresses. Providing the selected target's local visual features tells the action expert which object to act on at each step, reducing ambiguity when mapping observations to actions.

\noindent\textbf{GAD.} As shown in experiments \#3 and \#4, adding GAD substantially improves the overall task success rate compared with settings without GAD. These gains arise because changes in object position require the robot to adjust its approach direction. Providing the current interaction target and historical information alone still leaves the action expert to implicitly learn how to translate target position information into corresponding robot motion. GAD uses the relative position between the target and the end effector directly to decode displacement, allowing the robot to apply learned approach and alignment motions across different object layouts and thereby improving task completion rates.

\noindent\textbf{HC.} Experiments \#2 and \#4 show that adding HC further improves the average success rate. During sequential manipulation, similar current images can correspond to different manipulation stages, requiring different targets for subsequent actions. Historical observations provide information about preceding object motion, helping the model update interaction targets as the task progresses and reducing ambiguity in target selection during sequential pick-and-place.

\noindent\textbf{Action Chunk Length.} To examine the effect of prediction length, we compare different action chunk lengths in Table~\ref{tab:5}. Both policies execute the full predicted chunk. Our method outperforms SmolVLA at every tested length and achieves its highest success rate with a 10-step chunk. Success rates decrease as prediction length increases further. One possible explanation is that longer chunks require the policy to predict actions farther into the future from the current observation. Over this longer interval, changes in object positions and interaction targets become harder to anticipate, which can reduce task success.

\subsection{Responses To Target Displacement}
We further investigate the policy's mechanism using a LIBERO task in which an alphabet soup can is picked up and placed in a basket. We displace the can by 40 mm and 70 mm along two horizontal directions and evaluate visual localization and action responses separately.

\noindent\textbf{Visual Localization.} We train a linear position readout on SmolVLA visual features and examine the candidate positions extracted by TTS before confidence filtering. As shown in Fig.~\ref{fig:5}, target positions remain readable from SmolVLA's visual features, indicating that the visual representation retains information about position changes after object displacement. As the displacement range increases, the localization error from these features grows, while the candidate positions obtained with our lightweight selector remain closer to the target positions.

\noindent\textbf{Action Responses.} To further examine whether visual tracking information affects the action expert's action generation, we compare end-effector positions in Fig.~\ref{fig:6}. SmolVLA and OpenVLA outputs are largely concentrated in the central region and respond weakly to target displacement, while the end-effector positions of $\pi_{0.5}$ and our method shift with the target positions. Together with the visual localization results, this shows that the target position information retained by SmolVLA produces a weaker displacement response in its action outputs. Our method transfers visual target position changes into actual actions.

\section{Conclusion And Limitations}
GeoAct combines TTS for interaction target selection with target-relative action representations and geometric decoding, improving target alignment and sequential manipulation in lightweight VLA models. Simulation and real-world robot experiments show improvements across manipulation tasks, particularly under spatial relationship changes and in long-horizon tasks. Ablations and action-response experiments further show that directly using target positions in action generation helps the robot adjust its motion as targets change.

The current method has several limitations. First, GAD uses the position of the selected target candidate as a reference for end-effector motion. When the intended target is occluded or missed by the detector, the policy may select another candidate, steering the end effector away from the intended grasp or placement location. Changes in the candidate set can also cause the policy to switch targets before completing the current operation. Second, even after selecting and approaching the correct object, the policy may continue after slips or placement errors without regrasping or correcting placement. Future work could improve target tracking to preserve target identity during occlusions and use grasping and placement feedback to guide position correction, regrasping, and target switching.

\section*{LLM Usage Statement}

We used OpenAI Codex to assist with writing parts of the experimental code, polishing the manuscript, and searching for and organizing references. The technical content and implementation design were developed by the authors, and the experimental results were obtained through actual experiments.

{
\small
\bibliographystyle{ieeenat_fullname_linked}
\bibliography{references}
}

\clearpage
\setcounter{dbltopnumber}{3}
\maketitlesupplementary\appendix
\raggedbottom
\setlength{\textfloatsep}{10pt plus 1pt minus 1pt}
\setlength{\intextsep}{5pt plus 1pt minus 1pt}
\captionsetup[table]{skip=5pt}
\captionsetup[figure]{skip=6pt}
\widowpenalty=10000
\clubpenalty=10000
\section{Dataset Description}\label{sec:datasets}

\noindent This section describes the simulation datasets and real-world demonstrations used in our experiments. Table~\ref{tab:datasets} summarizes their embodiments, episode counts, frame counts, and recording rates.

\begin{table}[h]
\centering
\setlength{\tabcolsep}{2pt}
\resizebox{\columnwidth}{!}{%
\begin{tabular}{lllr rr}
\toprule
Type & Dataset & Embodiment & Episodes & Frames & FPS \\
\midrule
\multirow{3}{*}{Simulation} & LIBERO & Franka & 1,693 & 273,465 & 10 \\
& LIBERO-Plus & Franka & 14,347 & 2,238,036 & 20 \\
& Meta-World MT50 & Sawyer & 2,500 & 193,804 & 80 \\
\midrule
\multirow{3}{*}{Real-World} & Objects into cups & UR5 & 151 & 19,180 & 10 \\
& Cups onto plate & UR5 & 99 & 19,581 & 10 \\
& Cup onto cube & UR5 & 99 & 7,100 & 10 \\
\bottomrule
\end{tabular}}
\caption{Dataset statistics.}\label{tab:datasets}
\end{table}

\noindent\textbf{Simulation Benchmarks.} We use the training demonstrations from LIBERO, LIBERO-Plus, and Meta-World MT50. LIBERO covers 40 tasks across the Spatial, Object, Goal, and Long suites, with 273,465 frames. LIBERO-Plus extends these tasks with changes to object layouts, robot initial states, camera views, language instructions, and scene appearance, providing 2,238,036 frames. These changes require the policy to adjust its actions to the current scene. Both benchmarks provide an external camera view and a wrist view. Meta-World MT50 contains 50 manipulation tasks and 193,804 frames, covering pushing, insertion, and articulated-object manipulation with observations from a single camera.

\noindent\textbf{Real-World Experiment.} We use a UR5 robot equipped with a DH-Robotics PGC 300-60 gripper and two Intel RealSense D435 cameras, providing a fixed external view and a wrist view. We use a Meta Quest 3 to teleoperate the robot arm and collect demonstrations. The three datasets contain 349 demonstrations and 45,861 frames in total, sampled at 10 Hz. Each demonstration records visual observations, robot states, and corresponding actions. Across the three tasks, we vary the starting positions of the objects while keeping the instruction for each task fixed.

\begin{figure}[tbp]
\centering
\includegraphics[width=0.92\columnwidth]{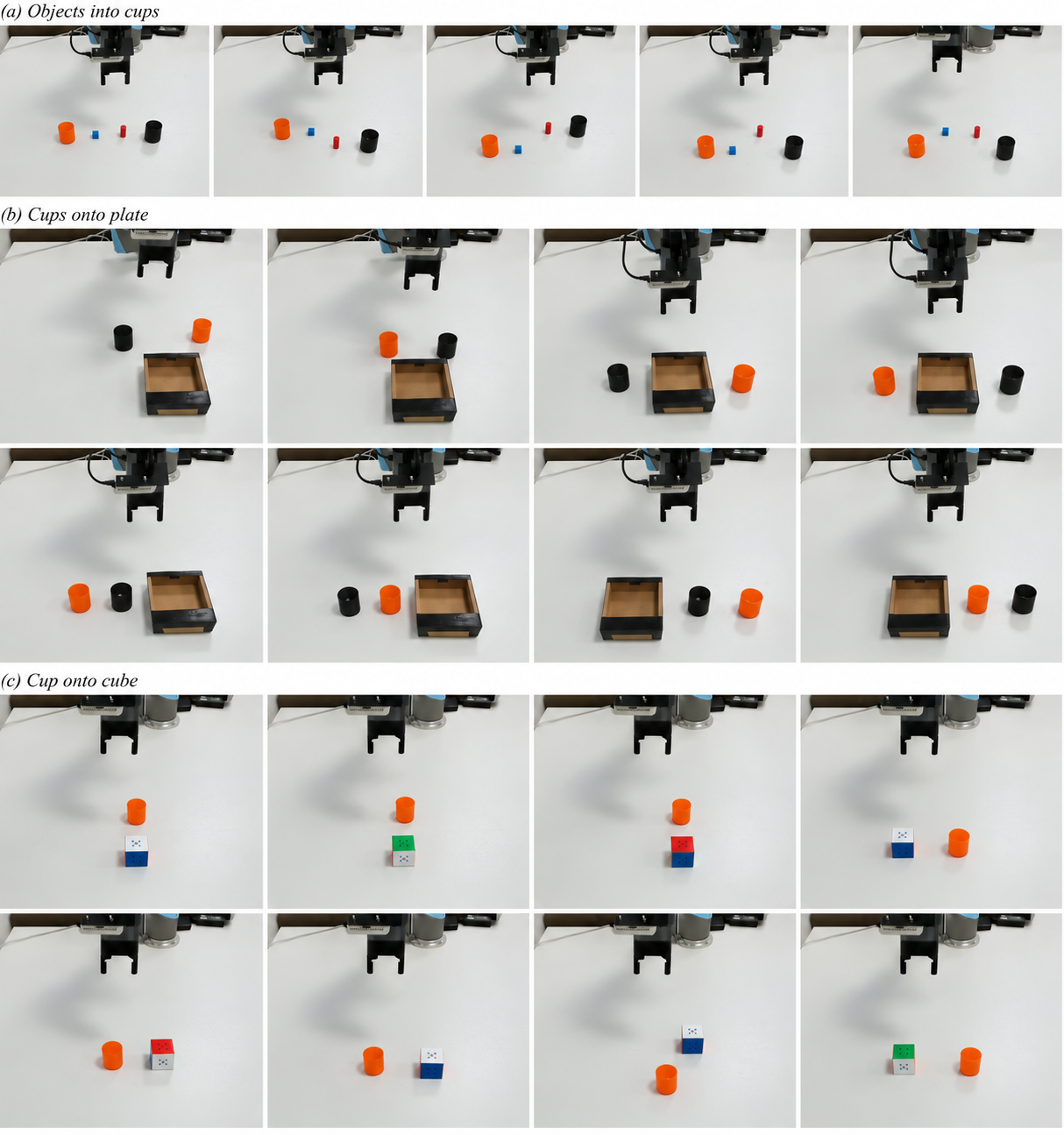}
\caption{Initial layouts for the three real-world tasks. Each image shows a different starting arrangement.}\label{fig:layouts}
\end{figure}

\noindent\textbf{Objects into Cups.} In this task, the robot must first place the red cylinder in the black cup and then place the blue block in the orange cup. As shown in Fig.~\ref{fig:layouts}(a), this task has five different initial layouts. We vary the spacing between the objects and shift them forward or backward on the table, so that an approximately horizontal arrangement becomes staggered. The grasp locations and the directions from each object to its receiving cup therefore change across layouts, while the object--cup assignments and manipulation order remain the same.

\noindent\textbf{Cups onto Plate.} In this task, the robot must place the black cup on the plate first, followed by the orange cup. The eight initial layouts in Fig.~\ref{fig:layouts}(b) include swapping the positions of the black and orange cups and placing the cups behind the plate, on opposite sides of it, or together on one side. The robot must pick up the cups in the color order specified by the instruction and move each cup from its starting position to the same plate.

\noindent\textbf{Cup onto Cube.} In this task, the robot must place the orange cup on top of the cube. As shown in Fig.~\ref{fig:layouts}(c), this task has eight layouts in which the cup can start behind, in front of, or to either side of the cube, sometimes with a diagonal offset. These changes alter the direction in which the robot carries the cup after grasping it. We also rotate the cube to expose different top-face colors, including white, green, and red. The placement destination remains the cube's top surface across these changes in position and appearance.

\section{Training and Evaluation Details}
\label{sec:training_details}
We use these demonstrations to train the policy, then evaluate whether it completes the instructed tasks in simulation and on the real robot. To learn from a demonstration, the policy needs both the location of the current interaction target and the motion that the robot executes relative to it.

\subsection{Training Details}
\begin{table}[t]
\centering\small
\setlength{\tabcolsep}{2pt}
\begin{tabular*}{\columnwidth}{@{\extracolsep{\fill}}lrrr@{}}
\toprule
Benchmark & Batch & Updates & Peak LR \\
\midrule
LIBERO & 128 & 100K & $5\times10^{-5}$ \\
LIBERO-Plus & 64 & 100K & $10^{-4}$ \\
Meta-World MT50 & 64 & 100K & $10^{-4}$ \\
Real world & 64 & 60K & $5\times10^{-5}$ \\
\bottomrule
\end{tabular*}
\caption{Policy training settings. Batch denotes the global batch size, and LR denotes the learning rate.}
\label{tab:training_settings}
\end{table}
\noindent\textbf{Initialization and Optimization.} Table~\ref{tab:training_settings} summarizes the policy training settings. Our SmolVLA-based policies start from the official pretrained SmolVLA weights. In real-world experiments, each model starts from its respective official base checkpoint. We use AdamW with momentum coefficients of 0.9 and 0.95. On LIBERO, the learning rate warms up over 3,000 updates and then remains constant. The weight decay is $10^{-4}$, and the gradient norm is clipped to 1. On LIBERO-Plus and Meta-World, the learning rate warms up over 1,000 updates, then follows a cosine schedule to $2.5\times10^{-6}$. These two benchmarks use a weight decay of $10^{-10}$ and a gradient-norm limit of 10. Training uses NVIDIA RTX PRO 6000 GPUs with bfloat16 forward computation, and evaluation runs on a single NVIDIA RTX 4090 GPU.

\noindent\textbf{Trainable Modules.} We pretrain the localization network before policy training and then freeze its weights. By default, we keep the VLM backbone frozen throughout VLA model training. During policy training, we optimize TTS, HC, the wrist-feature readout, the mode prediction head, the module that conditions the action expert, and the action expert itself. Annotated targets and modes supply the conditions during training. At inference, the policy uses its predicted targets and modes and recomputes them after receiving a new observation.

\noindent\textbf{Action Representation.} The action expert generates a chunk of actions in the format required by each environment: on LIBERO and LIBERO-Plus, each action has three translation components, three rotation components, and a gripper command. Meta-World uses four components, comprising translation and gripper control. GAD converts the predicted translation encoding into end-effector displacement, while the remaining components retain the environment's action representation. In the module ablations, the policy predicts ten actions per chunk and executes all ten. The real-world policy also predicts ten-step chunks from the current observations and robot state. Its training data are sampled at 10 Hz.

\subsection{Evaluation Details}
\noindent\textbf{Simulation.} On LIBERO, we evaluate each of the 40 tasks over 50 episodes, giving 2,000 episodes in total. LIBERO-Plus includes 10,030 evaluation episodes covering changes in camera view, robot initial state, language, lighting, background, observation noise, and object layout. Meta-World MT50 evaluates 50 tasks over ten episodes each, giving 500 episodes. The simulator's task-completion signal determines success, and the reported success rate is the fraction of completed episodes.

\noindent\textbf{Real-World Layouts.} We evaluate the three tasks using the initial arrangements in Fig.~\ref{fig:layouts}. Each arrangement is repeated four times. Objects into cups uses five layouts, while cups onto plate and cup onto cube each use eight. The objects are reset before each trial, and the task instruction specifies the same manipulation order across layouts. For each trial, we record both how far the robot progresses through the instructed sequence and whether it completes the entire task.

\noindent\textbf{Subtask Completion Score.} SC gives partial credit for completing individual stages of the task. For objects into cups, placing the red cylinder into the black cup earns 0.5 points, and subsequently placing the blue block into the orange cup earns the remaining 0.5 points. For cups onto plate, placing the black cup on the plate earns 0.5 points, followed by another 0.5 points for placing the orange cup. The two tasks therefore score complete pick-and-place operations in the instructed order. For cup onto cube, lifting the orange cup earns 0.5 points, and placing it on the cube earns another 0.5 points. We average episode scores and multiply by 100 to obtain the reported SC.

\noindent\textbf{Full-Task Success Rate.} SR counts a trial as successful only when the robot completes the entire instructed sequence. Both objects must reach their assigned cups in the correct order for objects into cups, and both cups must be placed on the plate in the instructed order for cups onto plate. For cup onto cube, the cup must be placed stably on the cube. SR is the number of successful episodes divided by the number of evaluated episodes, multiplied by 100.

\subsection{Training Labels}
\noindent\textbf{Localization Labels.} We first mark the image coordinates of visible task objects and placement sites in each demonstration and use these points to supervise the heatmaps predicted by the localization network. In simulation, we obtain the 3D positions of the objects and placement sites from the simulator and project them into the image using the camera parameters. For the real robot, we extract the points directly from the recorded camera frames. We locate objects by color and contour and choose the point to annotate according to each object's shape. For example, we use the center of the opening for a cup and the center of the top face for a cube. The resulting heatmap marks the candidate locations in the image.

\noindent\textbf{Target and Mode Labels.} In simulation, we look ahead in the contact records along the demonstration trajectory and use the task information to identify the object or part the robot will interact with next. The subsequent interaction thus identifies the target for each step of the approach, even before contact occurs. As the robot moves on to the next interaction target, the target label changes accordingly. For the real robot, we identify the phases of a demonstration from the recorded gripper opening and closing events and end-effector motion, then review the video to confirm the target in each phase and when it changes.

Once we have identified the current interaction target, we assign a mode according to how the end effector moves. When the end effector approaches the target, we use geometric mode so that the action expert learns the displacement relative to that target. Once the end effector is near the target and begins to adjust its orientation or open or close the gripper, the operation continues, but the end effector may need to move only slightly. For these steps, as well as pauses during the operation and withdrawal afterward, we use free mode and retain the demonstrated translation commands.

\noindent\textbf{Wrist-View Correspondence.} To let the model read information about the same target from the wrist image, we establish correspondences between synchronized frames from the two views. We first identify the object associated with a candidate in the primary view, then label whether that object is visible in the corresponding wrist image and, if so, the region it occupies. This allows the model to read wrist-view features for the object being grasped and to switch to the current target during placement. We omit this supervision for frames with ambiguous correspondences.

\noindent\textbf{Encoding Demonstrated Actions.} Finally, we train the action expert using the control commands recorded in the demonstrations. The mode label determines how we represent translation at each step. In geometric mode, we use the current end-effector position and the demonstrated translation command to compute the commanded end position, then project the start and end positions into the image. From these positions, we compute how far the end effector moves along the target direction and along the perpendicular direction in the image, and how much its depth changes along the camera's optical axis. These three values form the translation encoding that the action expert predicts for that step. In free mode, the action expert learns the demonstrated XYZ translation command directly. We retain the rotation and gripper commands recorded in the demonstrations.

\subsection{Localization Network}
\begin{figure}[t]
\centering
\includegraphics[width=\columnwidth]{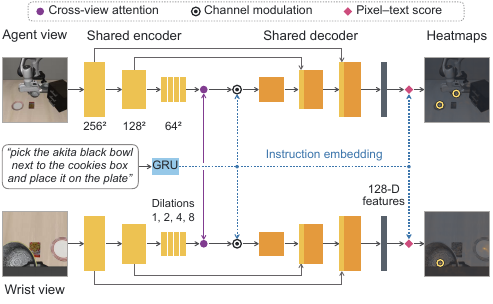}
\caption{Multiscale localization CNN. The upper and lower rows show the primary and wrist views, which share the same encoder and decoder. The instruction first modulates the image features and then scores each pixel to produce a heatmap for each view.}
\label{fig:cnn}
\end{figure}
\noindent\textbf{Multiscale Features.} Given the instruction and current images, the localization network first finds candidate targets relevant to the task, from which TTS selects the interaction target for each action step. We train this multiscale CNN on target positions annotated in demonstration images. As shown in Fig.~\ref{fig:cnn}, the primary and wrist views share an encoder. For each $256\times256$ RGB image, the encoder first applies a $3\times3$ convolution to extract 16 channels of local features that preserve details such as color changes and object edges. To identify objects from these details and their surroundings, the encoder downsamples twice, producing 32 channels at $128\times128$ and 64 channels at $64\times64$. At this last scale, convolutions with dilation rates of 1, 2, 4, and 8 capture progressively wider regions around each location. The encoder projects these features to 128 channels to incorporate information from the camera views and the instruction, and retains the two higher-resolution maps so the decoder can locate targets precisely in the original image.

\noindent\textbf{Language and View Information.} Several objects may appear in the same scene. To identify those relevant to the task, the network combines what the cameras see with the instruction. On the $64\times64$ feature maps, position and view embeddings identify the image location and camera view of each feature. With two views, 16 learned queries summarize each view, and each location in one view uses cross-attention to read relevant cues from the other view's summary. With a single camera, the network uses that view's features directly. The network then represents each word of the instruction as a 64-dimensional vector and uses a GRU to read the words in order, producing a 128-dimensional vector for the whole instruction. This vector scales the visual feature channels so that the decoder can focus on objects relevant to the instruction.

\noindent\textbf{Heatmaps and Candidates.} The low-resolution features now carry task information, but locating targets in the original image requires finer spatial detail. Both views share a decoder that upsamples each feature map first to $128\times128$ and then to $256\times256$. At each step, the decoder combines the upsampled map with the encoder features saved at that resolution to recover details such as object edges. A linear projection maps the 32 channels at each pixel to a 128-dimensional local visual feature, and the network scores that location by taking the dot product of this feature with the instruction vector. The scores form a heatmap whose local peaks give the candidate target positions. On LIBERO, we retain up to eight candidates per view. For each candidate in the primary view, the network passes its image coordinates and local visual feature to TTS, allowing TTS to distinguish among candidates and obtain the position of the target it selects.

\noindent\textbf{Localization Pretraining.} The LIBERO localization comparison uses 5,000 updates with batches of 16 temporal pairs. AdamW starts from randomly initialized detector weights, with a peak learning rate of $3\times10^{-4}$, 100 warmup updates, a final learning rate of $10^{-5}$, and weight decay of $10^{-4}$. Each batch combines eight demonstration pairs and eight policy-observation pairs, sampled across tasks. The heatmap objective supervises labeled locations and changes between paired observations. After pretraining, the detector is frozen for policy training.

\begin{table}[t]
\centering\small
\setlength{\tabcolsep}{2pt}
\begin{tabular*}{\columnwidth}{@{\extracolsep{\fill}}lrrrr@{}}
\toprule
 & \multicolumn{2}{c}{Demonstrations} & \multicolumn{2}{c}{Policy rollouts} \\
Network & Recall & Precision & Recall & Precision \\
\midrule
Transformer & 85.4 & 99.7 & 85.5 & 99.3 \\
CNN & \textbf{97.0} & \textbf{99.9} & \textbf{95.8} & \textbf{99.9} \\
\bottomrule
\end{tabular*}
\caption{Main-view target localization on LIBERO (\%). Recall measures the fraction of visible task targets with a candidate within 8 pixels, averaged across tasks. Precision measures the fraction of candidates within 8 pixels of a visible labeled point. Bold marks the best result in each column.}
\label{tab:cnn_transformer}
\end{table}
\noindent\textbf{CNN and Transformer Comparison.} To test how the choice of encoder and decoder affects target localization, we replace the convolutional layers with a Transformer using $8\times8$ patches, six attention blocks, four heads per block, and a feature width of 128. A linear decoder maps the patch features back to pixel features, preserving the heatmap and candidate-feature interfaces. We evaluate both detectors on the same 13,325 held-out demonstration frames and 3,163 held-out policy-rollout frames. Both networks achieve high precision, but the CNN misses fewer visible task targets than the Transformer on both demonstrations and policy rollouts (Table~\ref{tab:cnn_transformer}). We therefore use the multiscale CNN to provide TTS with candidate target positions and their local visual features.

\subsection{Policy Modules}
TTS uses these candidate features to choose a target separately for each step in the action chunk. On LIBERO, each of the ten prediction steps has a 256-dimensional query. Two four-head cross-attention layers let it read the VLM context and candidate features in sequence. The resulting query scores the candidates, and HC uses a $28\to128\to256$ MLP to adjust those scores using past visual observations. The highest-scoring candidate supplies the target feature and position for that step.

The selected target feature reads an $8\times8$ grid of 960-dimensional wrist features. A $512\to128\to1$ head predicts the decoding mode, and a $256\to720$ projection supplies the action expert's conditioning input. The action expert uses this conditioning input to predict the translation encoding. In geometric mode, GAD uses the position of the selected target to convert this encoding into end-effector displacement. Rotation and gripper commands are generated by the shared action expert.

\begin{table}[t]
\centering\small
\begin{tabular*}{\columnwidth}{@{\extracolsep{\fill}}lr@{}}
\toprule
Component & Parameters (K) \\
\midrule
Localization CNN (frozen) & 268.3 \\
Candidate encoding and target selection & 1,065.9 \\
Wrist feature readout & 690.4 \\
Mode prediction and action conditioning & 252.9 \\
History correction & 36.7 \\
Geometric decoding & 0 \\
\midrule
Total & 2,314.2 \\
\bottomrule
\end{tabular*}
\caption{Parameters added to SmolVLA on LIBERO. The localization CNN is frozen during policy training.}
\label{tab:added_parameters}
\end{table}
Table~\ref{tab:added_parameters} summarizes the added parameters. The full set contains approximately 2.31 million parameters, of which approximately 2.05 million are optimized with the policy. GAD performs the geometric conversion without trainable parameters. The additional learned modules therefore focus on locating and selecting targets and using their features to condition the action expert.

\subsection{Training and Inference Cost}
\noindent\textbf{Training Time.} We train each policy on a single GPU. Since the visual encoder is frozen, we precompute its image features and read them from a disk-backed cache during optimization, avoiding repeated visual encoding. For LIBERO, the BF16 features for 273,465 frames from two camera views occupy approximately 62.6 GiB, with 64 feature vectors of dimension 960 per view. Table~\ref{tab:training_time} reports the recorded policy-optimization time for each benchmark.

\begin{table}[!htbp]
\centering\small
\setlength{\tabcolsep}{3pt}
\begin{tabular*}{\columnwidth}{@{\extracolsep{\fill}}lrrr@{}}
\toprule
Benchmark & Batch size & Updates & Time (h) \\
\midrule
LIBERO & 128 & 100K & 4.99 \\
LIBERO-Plus & 64 & 100K & 7.49 \\
Meta-World MT50 & 64 & 100K & 1.81 \\
Real world & 64 & 60K & 2.53 \\
\bottomrule
\end{tabular*}
\caption{Single-GPU policy-training time with cached visual features. Localization pretraining and evaluation are timed separately.}
\label{tab:training_time}
\end{table}

\noindent\textbf{Inference Cost.} We measure online inference on an NVIDIA RTX 4090 GPU using BF16 precision and a batch size of one. Each call generates ten actions with ten denoising steps. Timing covers RGB preprocessing, visual encoding, candidate extraction, action generation, and returning the actions to the CPU. We use 40 recorded observations, warm up the policy for ten calls, and measure 60 calls.

\begin{table}[!htbp]
\centering\small
\setlength{\tabcolsep}{3pt}
\begin{tabular*}{\columnwidth}{@{\extracolsep{\fill}}lrrr@{}}
\toprule
Method & Median (ms) & P95 (ms) & Memory (GiB) \\
\midrule
SmolVLA & 148.1 & 150.3 & 0.903 \\
Ours & 163.0 & 165.9 & 0.973 \\
\bottomrule
\end{tabular*}
\caption{Online inference cost per ten-step action chunk. Memory is peak GPU tensor allocation measured by PyTorch.}
\label{tab:inference_cost}
\end{table}
\begin{table*}[!t]
\centering
\caption{Module ablations on LIBERO-Plus and Meta-World MT50, with results by perturbation on LIBERO-Plus. A check mark indicates an active module. All entries are success rates (\%). Bold marks the best result in each column.}
\label{tab:supp_modules}
\small
\setlength{\tabcolsep}{2pt}
\begin{tabular*}{\textwidth}{@{}l|c@{\hskip2\tabcolsep\extracolsep{\fill}}cc|rrrrr|rrrrr@{}}
\toprule
\multirow{2}{*}{Name} & \multicolumn{3}{c|}{Modules}
 & \multicolumn{5}{c|}{LIBERO-Plus}
 & \multicolumn{5}{c}{Meta-World MT50} \\
 & TTS & HC & GAD & Spatial & Object & Goal & Long & Overall & Easy & Med. & Hard & V. Hard & Overall \\
\midrule
Baseline &  &  &  & 70.7 & 73.0 & 66.3 & 60.5 & 67.6 & 83.6 & 67.3 & 61.7 & 72.0 & 76.2 \\
\midrule
\#1 & $\checkmark$ &  &  & 72.7 & 79.2 & 66.8 & 59.0 & 69.4 & 83.2 & 62.7 & 76.7 & 68.0 & 76.4 \\
\#2 & $\checkmark$ & $\checkmark$ &  & 73.9 & 80.7 & 70.5 & 67.7 & 73.2 & 87.1 & \textbf{84.5} & 78.3 & 72.0 & 84.0 \\
\#3 & $\checkmark$ &  & $\checkmark$ & 78.8 & 82.5 & 73.9 & 65.7 & 75.2 & 84.6 & 74.5 & \textbf{86.7} & 80.0 & 82.2 \\
\#4 & $\checkmark$ & $\checkmark$ & $\checkmark$ & \textbf{82.7} & \textbf{87.7} & \textbf{74.8} & \textbf{75.7} & \textbf{80.2} & \textbf{90.4} & 81.8 & \textbf{86.7} & \textbf{88.0} & \textbf{87.8} \\
\bottomrule
\end{tabular*}

\vspace{3pt}
\begin{tabular*}{\textwidth}{@{}l|r@{\hskip2\tabcolsep\extracolsep{\fill}}rrrrrr@{}}
\toprule
\multirow{2}{*}{Name} & \multicolumn{7}{c}{LIBERO-Plus perturbations} \\
 & Camera & Robot initial state & Language & Light & Background & Noise & Layout \\
\midrule
Baseline & 89.6 & 21.6 & 39.9 & 90.1 & 84.0 & 88.9 & 68.1 \\
\midrule
\#1 & 87.9 & 28.4 & 46.0 & 91.0 & 85.3 & 86.9 & 69.2 \\
\#2 & 90.2 & 32.6 & 49.4 & 93.6 & 92.1 & 91.8 & 72.5 \\
\#3 & 85.1 & 46.1 & 52.0 & 95.0 & 90.6 & 89.1 & 77.2 \\
\#4 & \textbf{90.6} & \textbf{54.2} & \textbf{58.7} & \textbf{96.4} & \textbf{94.9} & \textbf{93.9} & \textbf{80.4} \\
\bottomrule
\end{tabular*}
\end{table*}
GeoAct adds target selection and geometric action decoding to SmolVLA with only modest increases in median latency (14.9 ms per ten-step action chunk) and peak GPU tensor memory (0.070 GiB), as shown in Table~\ref{tab:inference_cost}. The policy takes about 0.16 seconds (median) to predict an action chunk, generating commands for several subsequent action steps in a single prediction.

\section{Additional Experimental Results}\label{sec:simulation_ablations}
We compare the policy modules on LIBERO-Plus and Meta-World MT50, then examine two choices within the policy: how to encode displacement and how much visual history to use. After examining training and execution settings in simulation, we follow individual grasps and placements on the real robot to see how the policy responds when objects change position.

\subsection{Module Ablations}\label{sec:supp_module_ablations}
Table~\ref{tab:supp_modules} compares the contributions of task-related target selection (TTS), history correction (HC), and geometric action decoding (GAD) on these two benchmarks. All configurations predict and execute 10 actions per chunk.

\noindent\textbf{TTS.} On LIBERO-Plus, adding TTS alone (\#1) yields the largest gains under language and robot initial-state perturbations. When an instruction is rephrased or the robot starts from a different position, the policy still needs to identify the object named in the instruction in the current view. On MT50, TTS alone yields a small overall gain, with most of the improvement in the Hard group. This group includes assembly and picking an object out of a hole, both of which require the robot to locate the part it needs to interact with before proceeding.

\noindent\textbf{HC.} On MT50, the improvement is more pronounced once HC is added. Compared with TTS alone, adding HC in \#2 raises overall success by 7.6 percentage points, with the largest gain in the Medium group. This group includes closing a box and placing an object in a basket. A single frame may show the gripper near the object at different stages of the task, while the motion of the gripper and object over the preceding frames helps the policy distinguish those stages. On LIBERO-Plus, adding HC also improves success on the Long suite. These tasks involve several successive operations, so the next interaction target also depends on which actions the robot has already completed.

\noindent\textbf{GAD.} With TTS and HC selecting the current interaction target, adding GAD increases overall success by 7.0 percentage points on LIBERO-Plus and 3.8 points on MT50 (Table~\ref{tab:supp_modules}, rows \#2 and \#4). These gains show that once the policy selects a target, how it uses the target position to generate actions also matters. Even for the same target, a change in the starting position of the end effector changes both the direction and the distance it must travel. GAD decodes displacement directly from the relative position of the target and the end effector, allowing the robot to adjust its approach and alignment to their current positions. This helps explain why the robot is more successful when its initial state changes on LIBERO-Plus and when tasks on MT50 require precise alignment with an object or tool.

\subsection{Translation Representation}
\begin{table*}[!t]
\centering\small
\caption{Translation representations across three simulation benchmarks. Values are success rates (\%). Bold marks the best result in each column.}
\label{tab:supp_xyz_control}
\setlength{\tabcolsep}{1.5pt}
\begin{tabular*}{\textwidth}{@{}l@{\hskip4pt\extracolsep{\fill}}rrrrr|rrrrr|rrrrr@{}}
\toprule
\multirow{2}{*}{Representation} & \multicolumn{5}{c|}{LIBERO} & \multicolumn{5}{c|}{LIBERO-Plus} & \multicolumn{5}{c}{Meta-World MT50}\\
 & Spatial & Object & Goal & Long & Overall & Spatial & Object & Goal & Long & Overall & Easy & Med. & Hard & V. Hard & Overall\\
\midrule
Direct XYZ & 88.0 & \textbf{99.2} & 93.8 & 78.4 & 89.9 & 74.2 & 81.9 & 70.5 & 67.1 & 73.4 & 87.9 & 79.1 & 83.3 & 76.0 & 84.2\\
XYZ + position & 83.0 & 99.0 & 91.0 & 75.2 & 87.1 & 74.1 & 82.0 & 70.7 & 68.2 & 73.7 & 85.7 & 76.4 & \textbf{88.3} & 78.0 & 83.2\\
GAD & \textbf{97.2} & 98.8 & \textbf{95.4} & \textbf{92.4} & \textbf{96.0} & \textbf{82.7} & \textbf{87.7} & \textbf{74.8} & \textbf{75.7} & \textbf{80.2} & \textbf{90.4} & \textbf{81.8} & 86.7 & \textbf{88.0} & \textbf{87.8}\\
\bottomrule
\end{tabular*}
\end{table*}

In Sec.~\ref{sec:supp_module_ablations}, adding GAD improved overall success on both benchmarks. Could the action expert achieve similar gains if it received the target and end-effector positions as inputs and still predicted XYZ displacement directly? To answer this question, we compare the three translation representations in Table~\ref{tab:supp_xyz_control} across three simulation benchmarks.

In Direct XYZ, the action expert receives the selected target's local visual features and predicts how far the end effector should move along each of the robot's three Cartesian axes at each action step. Together, these components determine the direction and distance of the movement. XYZ + position keeps the same output and adds the target's image coordinates, its image-plane offset from the end effector, and the end effector's depth in the camera frame through a learned projection with 35,072 parameters. Even with these inputs, the expert must learn from demonstrations how to convert the relative positions of the target and the end effector into displacements along the three axes. When the same object moves to the other side of the end effector, the task is still to approach it, but the expert must change its output to move toward the object's new position.

GAD incorporates this calculation into decoding. In geometric mode, GAD uses the current image positions of the target and the end effector to define two directions in the image plane: one toward the target and one perpendicular to it. The action expert predicts a movement coefficient for each direction and a change in depth. The first coefficient specifies what fraction of the current image-plane distance to the target to cover in one step. The second controls the sideways adjustment. For motion toward the target, a given coefficient always covers the same fraction of the current image-plane distance. As the target direction changes, GAD adjusts the approach direction accordingly. As the target gets closer, the same coefficient yields a shorter image displacement. For example, if a cup is 20 pixels to the left of the gripper, a coefficient of 0.5 gives a displacement of 10 pixels to the left. If the cup is instead positioned 20 pixels to the right of the gripper, the same coefficient gives a displacement of 10 pixels to the right. A single coefficient can thus represent approach motions in opposite directions across layouts. The action expert can learn from these demonstrations what fraction of the distance to cover at each step, and GAD converts that prediction into a displacement using the relative positions of the target and end effector at execution time.

Providing position as an input has different effects across benchmarks: on LIBERO, Direct XYZ reaches 89.9\% and XYZ + position reaches 87.1\%. On LIBERO-Plus, adding position inputs raises success from 73.4\% to 73.7\%, while on MT50 it falls from 84.2\% to 83.2\%. Using the target position to decode the displacement yields the highest overall success on all three benchmarks: 96.0\% on LIBERO, 80.2\% on LIBERO-Plus, and 87.8\% on MT50. On LIBERO, Spatial and Long account for the largest gains over XYZ + position. On Object, XYZ + position reaches 99.0\% and GAD reaches 98.8\%. On MT50, XYZ + position has the highest success on Hard, and GAD has the highest success on Very Hard and across all difficulty groups combined.

\subsection{History Length}\label{sec:history_execution}
\begin{table}[!htbp]
\centering\small
\caption{Success rates (\%) by history length. Bold marks the best result in each row.}
\label{tab:history_length}
\setlength{\tabcolsep}{2pt}
\begin{tabular*}{\linewidth}{@{}l|r@{\hskip2\tabcolsep\extracolsep{\fill}}rrrr@{}}
\toprule
\multirow{2}{*}{Benchmark} & \multicolumn{5}{c}{Past observations}\\
 & 1 & 2 & 3 & 4 & 5\\
\midrule
LIBERO   & \textbf{96.0} & \textbf{96.0} & 95.2 & 95.4 & 95.4\\
LIBERO-Plus       & 79.5 & 80.1 & 79.3 & \textbf{80.2} & 79.1\\
Meta-World MT50   & \textbf{87.8} & 86.0 & 85.8 & 83.2 & 86.8\\
\bottomrule
\end{tabular*}
\end{table}

The results in Sec.~\ref{sec:supp_module_ablations} show that past observations help the policy select the current interaction target. We now examine how far back HC needs to look. Starting from the current frame, we sample one to five past images at two-frame intervals. With the shortest history, the policy compares the current frame with the one from two frames earlier, while the longest history extends ten frames back. In every setting, the policy predicts and executes ten actions per chunk. On LIBERO, one or two past observations already give the highest success rate (Table~\ref{tab:history_length}). We think this is because the primary and wrist views already give a clear view of the gripper relative to the object, so one recent frame usually suffices to tell whether the gripper is approaching the object or has already begun to move it. Looking further back then adds little information about which target to interact with next.

On LIBERO-Plus, two and four past observations perform similarly, with a slight advantage for four. We attribute this pattern to changes in camera viewpoint and object layout. From a different viewpoint, the same approach toward an object may appear as only a small change in position between nearby frames. A slightly longer interval can make it easier to see which object the gripper is approaching or which object has begun to move with it. On MT50, a single past observation gives the highest success rate. We think that for tasks such as pushing and insertion, the most useful cue for selecting the current interaction point is where the end effector has just been moving. Once the end effector makes contact and begins to push or insert the object, older frames may still show the approach before contact. Including those frames brings motion from the preceding phase into the current target selection. This suggests that LIBERO-Plus benefits from motion that becomes clearer over several frames, while MT50 relies more on the change that has just occurred.

\subsection{Training Seeds}
\begin{table*}[!t]
\centering\small
\caption{Success rates (\%) across three training seeds. Each benchmark uses the same evaluation episodes across seeds. SD is the sample standard deviation in percentage points.}
\label{tab:history_seeds}
\setlength{\tabcolsep}{1.5pt}
\begin{tabular*}{\textwidth}{@{}l@{\hskip4pt\extracolsep{\fill}}rrrrr|rrrrr|rrrrr@{}}
\toprule
\multirow{2}{*}{Training seed} & \multicolumn{5}{c|}{LIBERO} & \multicolumn{5}{c|}{LIBERO-Plus} & \multicolumn{5}{c}{Meta-World MT50}\\
 & Spatial & Object & Goal & Long & Avg. & Spatial & Object & Goal & Long & Overall & Easy & Med. & Hard & V. Hard & Overall\\
\midrule
1000 & 97.2 & 98.8 & 95.4 & 92.4 & 96.0 & 82.7 & 87.7 & 74.8 & 75.7 & 80.2 & 90.4 & 81.8 & 86.7 & 88.0 & 87.8\\
1001 & 95.2 & 99.6 & 94.2 & 91.0 & 95.0 & 80.8 & 85.5 & 73.8 & 71.9 & 78.0 & 89.6 & 85.5 & 85.0 & 74.0 & 86.6\\
1002 & 94.0 & 99.4 & 94.8 & 88.4 & 94.2 & 81.4 & 87.1 & 74.1 & 71.5 & 78.5 & 91.1 & 79.1 & 91.7 & 84.0 & 87.8\\
\midrule
Mean & 95.5 & 99.3 & 94.8 & 90.6 & 95.0 & 81.7 & 86.8 & 74.2 & 73.1 & 78.9 & 90.4 & 82.1 & 87.8 & 82.0 & 87.4\\
SD & 1.6 & 0.4 & 0.6 & 2.0 & 0.9 & 1.0 & 1.1 & 0.5 & 2.3 & 1.2 & 0.7 & 3.2 & 3.5 & 7.2 & 0.7\\
\bottomrule
\end{tabular*}
\end{table*}

The preceding experiments examined how each module contributes to task success. We now ask whether our method retains its advantage over SmolVLA on each benchmark when trained with different random seeds. We train the same policy with three random seeds on each of the LIBERO, LIBERO-Plus, and Meta-World MT50 benchmarks. Within each benchmark, all three runs use the same training configuration, and we evaluate the resulting models on the same tasks and initial states so that their performance can be compared directly.

As shown in Table~\ref{tab:history_seeds}, our method achieves a higher overall success rate than SmolVLA for every training seed on all three benchmarks. Across the three runs, mean success rates reach 95.0\% on LIBERO, 78.9\% on LIBERO-Plus, and 87.4\% on MT50, with a standard deviation of at most 1.2 percentage points on each benchmark. On LIBERO-Plus, for example, even the lowest of the three success rates is 78.0\%, which exceeds SmolVLA's 67.6\% by 10.4 percentage points. Our method thus retains its advantage across training runs for the multitask manipulation setting of LIBERO, the environmental perturbations in LIBERO-Plus, and the varied manipulation tasks in MT50. Performance varies most across runs in the Long suites of both LIBERO benchmarks and the Very Hard group of MT50, possibly because tasks that require several consecutive operations or precise alignment are more sensitive to errors in individual actions.

\subsection{Model Design}
\begin{table}[!htbp]
\centering\small
\caption{Additional model ablations on LIBERO. Values are success rates (\%). Bold marks the best result in each group.}
\label{tab:local_condition}
\label{tab:representation_backbone}
\setlength{\tabcolsep}{2pt}
\begin{minipage}[t]{\columnwidth}
\vspace{0pt}
\begin{tabular*}{\linewidth}{@{\extracolsep{\fill}}l|rrrrr@{}}
\toprule
Setting & Spatial & Object & Goal & Long & Avg.\\
\midrule
Ours & \textbf{97.2} & 98.8 & \textbf{95.4} & \textbf{92.4} & \textbf{96.0}\\
\shortstack[l]{Free mode w/o\\target features} & 94.0 & \textbf{100.0} & 94.6 & 85.0 & 93.4\\
Depth-only loss & 95.4 & 98.0 & 92.6 & 86.8 & 93.2\\
\bottomrule
\end{tabular*}
\end{minipage}
\par\smallskip
\begin{minipage}[t]{\columnwidth}
\vspace{0pt}
\begin{tabular*}{\linewidth}{@{\extracolsep{\fill}}ll|r@{}}
\toprule
Group & Setting & Avg.\\
\midrule
GAD components & Translation & \textbf{94.5}\\
 & Translation and rotation & 93.8\\
\bottomrule
\end{tabular*}
\end{minipage}
\end{table}

We further examine how the action expert uses information about the selected target on LIBERO (Table~\ref{tab:local_condition}). In free mode, the action expert directly predicts the three-dimensional displacement of the end effector. We first ask whether knowing which target to interact with still helps the expert predict this displacement. To test this, we keep the free-mode output representation and remove only the selected target features and the wrist-view features retrieved using that target. The average success rate drops from 96.0\% to 93.4\%, with the largest drop on the Long suite. This result shows that even when the action expert predicts displacement directly, visual information about the current target helps it generate more appropriate actions.

In geometric mode, the action expert predicts image-plane motion and a change in depth, which together determine the decoded three-dimensional displacement. Even with an accurate depth prediction, an error in image-plane motion can cause the end effector to miss its intended position. We therefore compare two ways of training the expert. When the geometric loss constrains only depth, the average success rate is 93.2\%. When the loss accounts for how errors in both image-plane motion and depth affect the end-effector displacement, the average success rate rises to 96.0\%.

Finally, we examine whether GAD is also useful for rotation. The relative position of the target and the end effector provides a direction for translation, while the required gripper orientation also depends on the operation being performed. We use the version without visual history for this comparison. Applying GAD only to translation yields an average success rate of 94.5\%, compared with 93.8\% when we also apply it to rotation. We therefore use GAD for translation and retain the original representation for rotation commands.

\subsection{Prediction and Execution Lengths}
\begin{table}[!htbp]
\centering\small
\caption{Success rates (\%) by prediction length $H$ and executed steps $k$ on LIBERO. The upper panel reports overall success, with the best result per row in bold. The lower panel compares task suites at $k=10$ and at GeoAct's best tested $k$ for each longer prediction length.}
\label{tab:execution_length}
\setlength{\tabcolsep}{2pt}
\begin{tabular*}{\linewidth}{@{}rlr@{\hskip2\tabcolsep\extracolsep{\fill}}rrrrr@{}}
\toprule
\multirow{2}{*}{$H$} & \multirow{2}{*}{Method} & \multicolumn{6}{c}{Executed steps $k$}\\
 & & 1 & 5 & 10 & 20 & 30 & 50\\
\midrule
10 & SmolVLA & 77.4 & 82.4 & \textbf{82.8} & --- & --- & ---\\
   & Ours  & 82.7 & 93.1 & \textbf{96.0} & --- & --- & ---\\
\midrule
30 & SmolVLA & 76.1 & 80.3 & \textbf{81.1} & 79.2 & 76.0 & ---\\
   & Ours  & 75.7 & 88.0 & 92.2 & \textbf{93.2} & 90.3 & ---\\
\midrule
50 & SmolVLA & 73.2 & 77.8 & \textbf{80.1} & 76.6 & 73.9 & 60.7\\
   & Ours  & 61.0 & 77.4 & 84.8 & 86.6 & \textbf{87.7} & 82.5\\
\bottomrule
\end{tabular*}
\par\smallskip
\begin{tabular*}{\linewidth}{@{}lr@{\hskip2\tabcolsep\extracolsep{\fill}}rrr|rrrr@{}}
 & \multicolumn{4}{c|}{SmolVLA} & \multicolumn{4}{c}{Ours} \\
$H$ & \multicolumn{2}{c}{30} & \multicolumn{2}{c|}{50} & \multicolumn{2}{c}{30} & \multicolumn{2}{c}{50} \\
$k$ & 10 & 20 & 10 & 30 & 10 & 20 & 10 & 30 \\
\midrule
Spatial & 76.8 & 76.8 & 79.8 & 71.8 & 93.0 & 92.2 & 86.8 & 85.8 \\
Object & 96.2 & 95.2 & 93.4 & 90.0 & 98.6 & 99.4 & 94.4 & 97.2 \\
Goal & 86.6 & 82.8 & 84.8 & 79.8 & 92.0 & 91.8 & 81.6 & 87.4 \\
Long & 64.6 & 61.8 & 62.4 & 54.0 & 85.2 & 89.4 & 76.2 & 80.2 \\
Avg. & 81.1 & 79.2 & 80.1 & 73.9 & 92.2 & 93.2 & 84.8 & 87.7 \\
\bottomrule
\end{tabular*}
\par\smallskip
\begin{minipage}{\linewidth}
Each setting uses 2,000 LIBERO episodes. Both policies peak at $H=k=10$. At $H=30$ and $H=50$, GeoAct peaks at $k=20$ and $k=30$, respectively. SmolVLA peaks at $k=10$ for both longer chunks.
\end{minipage}
\end{table}

The policy predicts a chunk of $H$ actions from its current observation, and the robot executes $k$ of them before taking a new observation and replanning. Choosing these lengths therefore requires considering both how far ahead the policy can predict from the current observation and when the robot should use a new observation to adjust its motion. As shown in Table~\ref{tab:execution_length}, both policies perform best when they predict and execute a full ten-step chunk, with our method reaching an average success rate of 96.0\% on LIBERO. With the execution length fixed at ten steps, success rates for both policies fall as the prediction length increases to 30 or 50 steps. We think this is because the relative positions of the gripper and the objects change during a pick-and-place task, and the next interaction target can also change, making actions further ahead harder to predict from the current observation alone. For a ten-step prediction, however, both policies also perform worse if they replan after only one or five steps. On these tasks, a ten-step chunk lets the robot carry out a short sequence of movements continuously and still use a fresh observation to plan the next sequence. We therefore predict and execute ten steps per chunk.

\begin{figure}[!tbp]
\centering
\includegraphics[width=\linewidth]{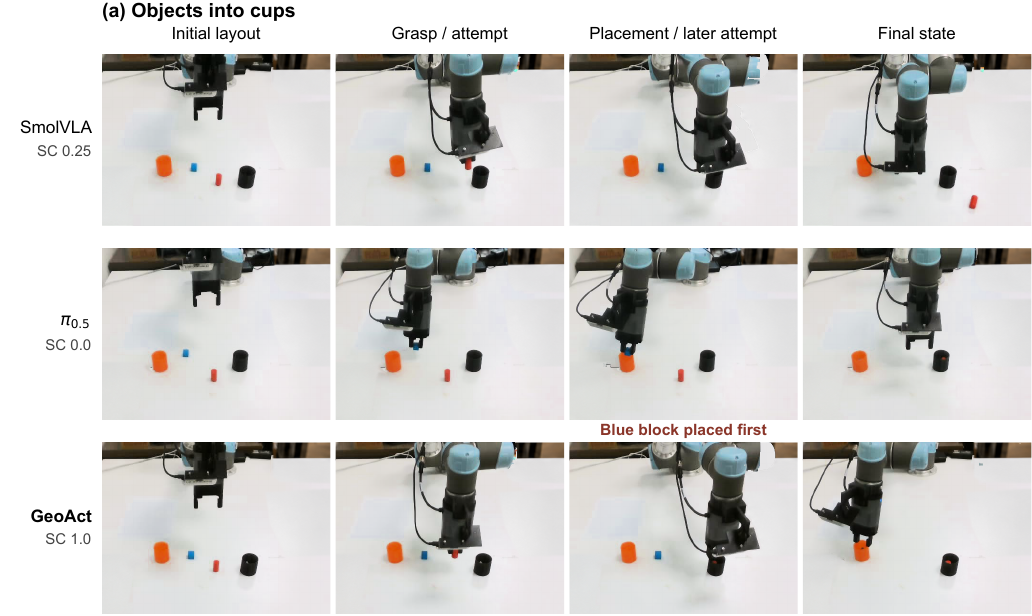}
\caption{Real-world execution of SmolVLA, $\pi_{0.5}$, and GeoAct. Objects into cups. Each row shows one closed-loop trial, with frames grouped by action stage. SC denotes the subtask completion score.}
\label{fig:execution}
\end{figure}
\begin{figure}[!tbp]
\centering
\includegraphics[width=\linewidth]{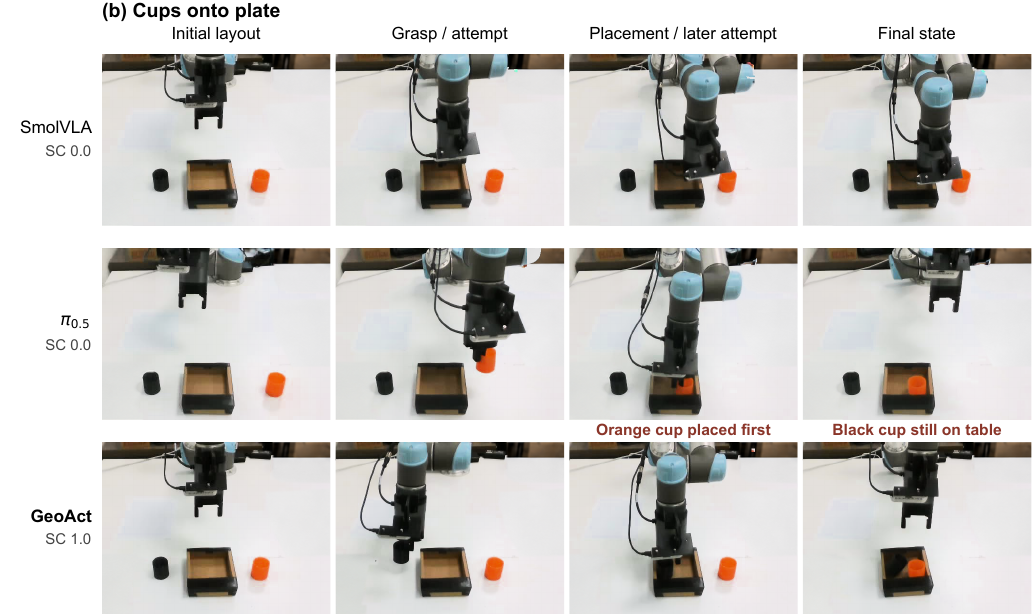}
\caption{Real-world execution of SmolVLA, $\pi_{0.5}$, and GeoAct. Cups onto plate. Each row shows one closed-loop trial, with frames grouped by action stage. SC denotes the subtask completion score.}
\label{fig:execution_cups}
\end{figure}
\begin{figure}[!tbp]
\centering
\includegraphics[width=\columnwidth]{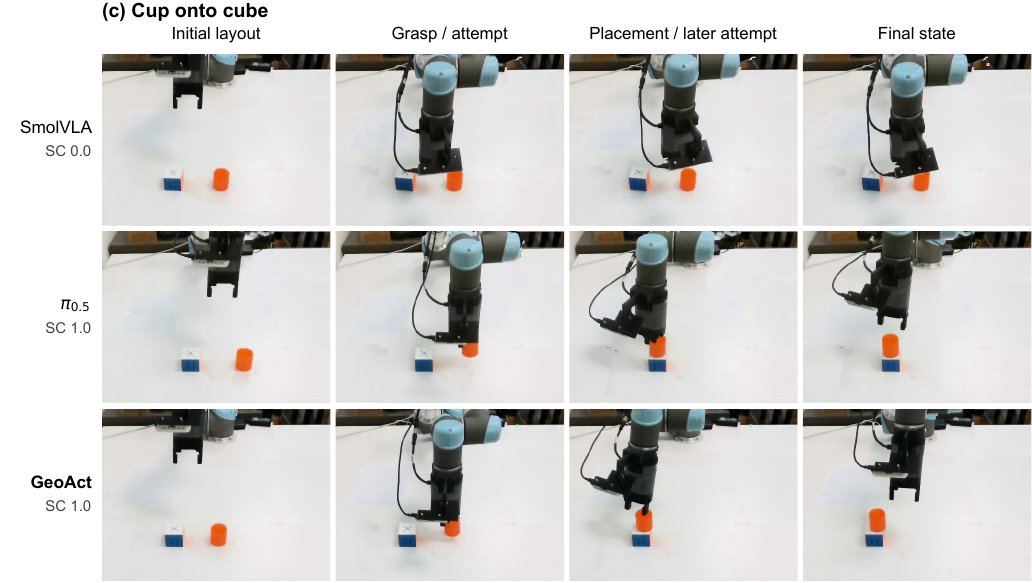}
\caption{Real-world execution of SmolVLA, $\pi_{0.5}$, and GeoAct. Cup onto cube. Each row shows one closed-loop trial, with frames grouped by action stage. SC denotes the subtask completion score.}
\label{fig:execution_cube}
\end{figure}
\begin{figure*}[!t]
\centering
\includegraphics[width=\textwidth]{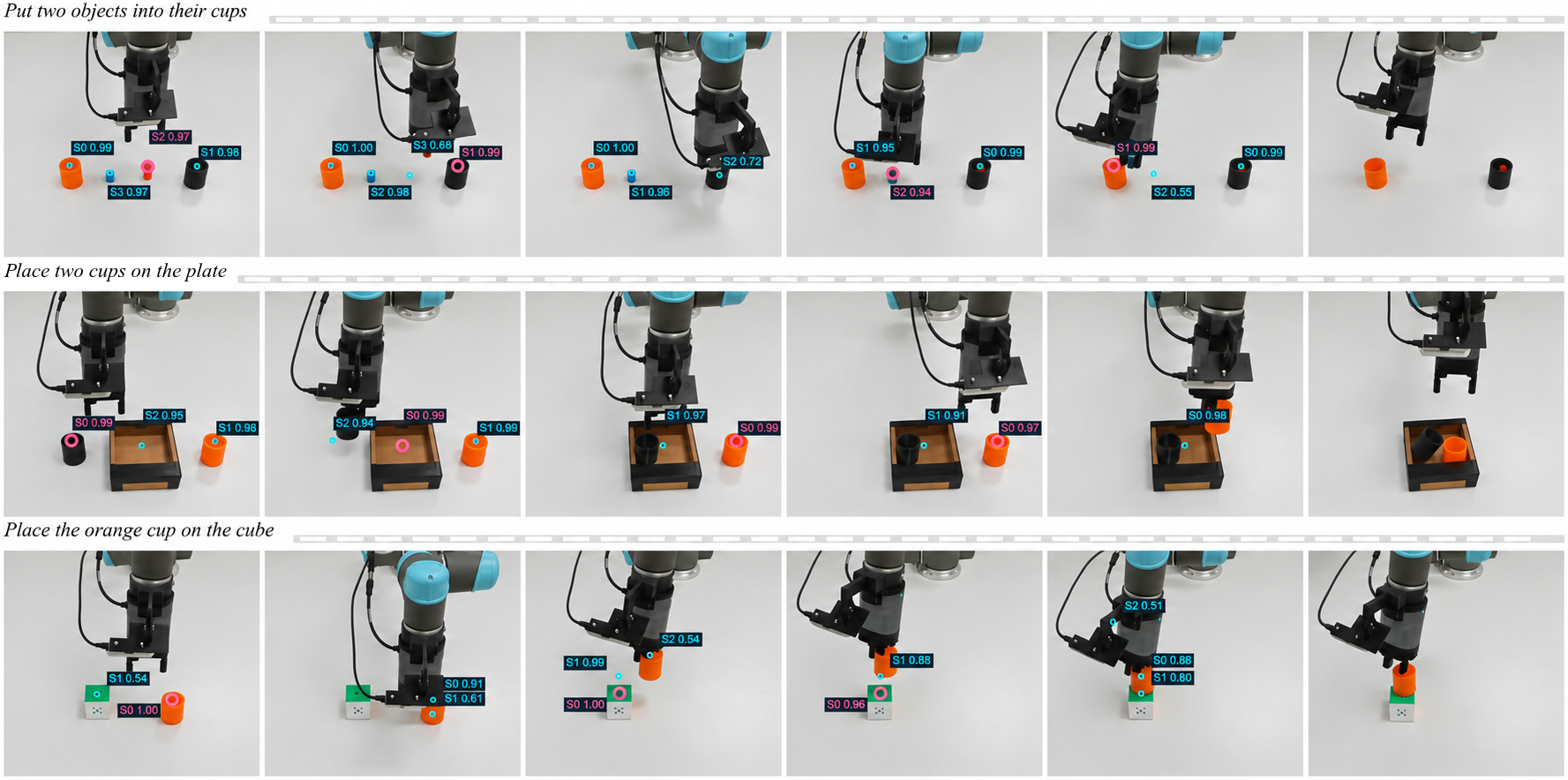}
\caption{Target selection during the three real-world tasks. Cyan markers show candidates, pink circles show selected targets, and scores indicate localization confidence.}
\label{fig:selection}
\end{figure*}

For longer predictions, we also examine how much of the chunk the robot should execute before replanning. Our method performs best when it executes 20 steps of a 30-step prediction and 30 steps of a 50-step prediction, while SmolVLA performs best with ten executed steps in both settings. With a 50-step prediction, increasing the execution length from ten to 30 steps yields the largest gains on Goal and Long for our method, but executing all 50 steps lowers its overall success rate from 87.7\% to 82.5\%. We think that executing a longer portion of the prediction helps the robot carry out successive actions smoothly, while taking a new observation before the chunk ends lets it adjust subsequent grasps and placements to the actual positions of the objects and gripper.

\subsection{Execution Across Layouts}

To identify where failures occur when object layouts change, we compare the execution of SmolVLA, $\pi_{0.5}$, and our method on three real-world tasks (Figs.~\ref{fig:execution}--\ref{fig:execution_cube}). SmolVLA often moves the gripper toward the object, but when objects are moved away from their usual locations in the demonstrations, its grasps and placements remain concentrated near those familiar locations. One possible explanation is that similar object layouts in the demonstrations often call for similar approach trajectories, so following familiar trajectories already allows the action expert to match many demonstrated actions. Even when its visual features capture a change in target position, the action expert may therefore still favor these trajectories, leaving its grasp and placement locations close to those commonly seen in the demonstrations. The $\pi_{0.5}$ policy generally reaches the objects, but in the two sequential tasks shown, swapping the object positions led it to reverse the instructed order and grasp the second object first.

Our method selects the interaction target from the instruction and current observation, then adjusts its motion using the relative position of the target and the end effector. This helps the robot reach the intended targets in order even when the layout changes. The final interaction can still fail. In the failures we observed, the robot reached the intended position but failed to secure the object or place it accurately. Once the robot reaches the target, the action expert must still coordinate small end-effector movements with the opening and closing of the gripper based on the current state of the object and gripper. The limited parameter count of the action expert may make it harder to learn the precise coordination these actions require.

\noindent\textbf{Objects into Cups.} The task requires the robot to place the red cylinder in the black cup first and then the blue block in the orange cup. In Fig.~\ref{fig:execution}, both $\pi_{0.5}$ and our method ultimately place each object in its assigned cup. The final frames look similar, but the difference is visible at the first grasp. The $\pi_{0.5}$ policy picks up the blue block first, places it in the orange cup, and only then returns to the red cylinder. Our method places the red cylinder in the black cup before turning to the blue block. Although both trials end with the correct arrangement, scoring the subtasks in the instructed order gives $\pi_{0.5}$ an SC of 0.0 and our method an SC of 1.0. Across all evaluated layouts, both methods achieve a full-task success rate of 70.0\%. The sequence in the figure illustrates one way $\pi_{0.5}$ loses credit on this task.

\noindent\textbf{Cups onto Plate.} In Fig.~\ref{fig:execution_cups}, the black and orange cups start on opposite sides of the plate, and the instruction specifies the black cup first. Since both cups go on the same plate, the first grasp and placement reveal how the three policies differ. SmolVLA moves its gripper over the plate, but both cups remain on the table at the end of the trial. The $\pi_{0.5}$ policy successfully picks up the orange cup and places it on the plate, while the black cup specified first in the instruction remains on the table. Both trials receive an SC of 0.0, although the failures occur at different stages. Our method picks up the black cup from one side of the plate, places it on the plate, and then reaches to the other side for the orange cup, completing both placements in order. Our method completes the full task in 22 of 32 trials, compared with 10 of 32 for $\pi_{0.5}$.

\noindent\textbf{Cup onto Cube.} Both preceding tasks require the robot to select a second object after the first placement. The task in Fig.~\ref{fig:execution_cube} requires only that the robot pick up the orange cup and place it on the cube, allowing us to examine a single pick-and-place operation. SmolVLA moves its gripper close to the cup and cube, but the orange cup stays on the table from the grasp attempt through the final frame. Both $\pi_{0.5}$ and our method lift the cup off the table and position it above the cube, where it remains upright after the gripper releases it. Across all trials on this task, $\pi_{0.5}$ succeeds every time, and our method succeeds in 68.8\% of trials. Taken together, the three tasks show that $\pi_{0.5}$ can execute a single pick and placement accurately, while its choice of which object to grasp first affects task success when the instruction specifies an order.

\subsection{Target Selection During Execution}

To see how our method follows the instructed order across successive grasps and placements, we track the target it selects at each stage in Fig.~\ref{fig:selection}. Cyan markers indicate candidate targets, and the pink circle marks the target that task-related target selection (TTS) selects for the current action step. In the objects-into-cups task, the model first selects the red cylinder. Using the cylinder's position as a reference, geometric action decoding (GAD) converts the action expert's prediction into an end-effector displacement that moves the gripper toward the cylinder. Once the gripper picks up the cylinder, the pink circle shifts from the cylinder to the black cup. GAD now uses the black cup's position as its reference, and the robot carries the cylinder toward the opening of the cup. After releasing the cylinder, the model selects the blue block, guiding the gripper away from the black cup and toward the next object. Once the gripper picks up the block, the target switches to the orange cup to guide the subsequent placement.

The other two tasks show the same pattern. In the cups-onto-plate task, the model selects the same plate after picking up each cup. In the cup-onto-cube task, the target switches just once, from the orange cup to the cube. Across all three tasks, each switch updates the reference position used by GAD, directing the next movement toward the target for the current operation.

\end{document}